\documentclass[10pt,twocolumn,letterpaper]{article}
\usepackage[pagenumbers]{cvpr}

\newcommand{\matan}[1]{\textbf{\color{Orange}[Matan: #1]}}

\usepackage{xfp} %
\usepackage{tikz}
\usetikzlibrary{arrows.meta}
\usepackage{colortbl}   %

\usepackage{placeins}
\definecolor{cvprblue}{rgb}{0.21,0.49,0.74}
\usepackage[breaklinks,colorlinks,allcolors=cvprblue]{hyperref}
\AtEndPreamble{%
    \crefname{appendix}{App.}{Apps.}%
    \Crefname{appendix}{App.}{Apps.}%
}

\newcommand{\StereoGraftMainDocument}{}
\newcommand{\StereoGraftTitle}{StereoGraft: Training-Free Text-To-Stereo Video Generation Via Stereo Branching}
\newcommand{\StereoGraftAuthors}{Israel Ben David, Noam Issachar, Matan Levy, Dani Lischinski}
\hypersetup{pdftitle={\StereoGraftTitle},pdfauthor={\StereoGraftAuthors}}

\title{StereoGraft: Training-Free Text-To-Stereo Video Generation\\Via Stereo Branching}
\author{Israel Ben David\textsuperscript{1}\quad
        Noam Issachar\textsuperscript{1}\quad
        Matan Levy\textsuperscript{2}\quad
        Dani Lischinski\textsuperscript{1}\\[4pt]
        \textsuperscript{1}Hebrew University of Jerusalem\quad
        \textsuperscript{2}Cornell University}

\newif\ifdraft
\drafttrue

\ifdraft
\newcommand{\israel}[1]{{\color{magenta}[\textbf{Israel:} #1]}}
\newcommand{\noam}[1]{{\color{cyan}[\textbf{Noam:} #1]}}
\newcommand{\dani}[1]{{\color{orange}[\textbf{Dani:} #1]}}
\providecommand{\matan}[1]{{\color{red}[\textbf{Matan:} #1]}}

\else
\newcommand{\israel}[1]{}
\newcommand{\noam}[1]{}
\newcommand{\dani}[1]{}
\renewcommand{\matan}[1]{}

\fi

\newcommand{\method}{\textsc{StereoGraft}}
\definecolor{rankfirst}{HTML}{FBF2CB}
\definecolor{ranksecond}{HTML}{F3E7D8}
\newcommand{\rone}[1]{\cellcolor{rankfirst}\textbf{\boldmath #1}}
\newcommand{\rtwo}[1]{\cellcolor{ranksecond}#1}
\DeclareRobustCommand{\rankbox}[2]{{\setlength{\fboxsep}{1pt}\colorbox{#1}{\vphantom{Ay}#2}}}
\DeclareRobustCommand{\rankkey}{Ranking highlights: \rankbox{rankfirst}{\textbf{1st}}, \rankbox{ranksecond}{2nd}.}
\DeclareRobustCommand{\rankkeyfirst}{Ranking highlights: \rankbox{rankfirst}{\textbf{1st}}.}

\begin{document}
\twocolumn[{%
\renewcommand\twocolumn[1][]{#1}%
\maketitle
\vspace{-25pt}
\begin{center}
\includegraphics[width=\textwidth]{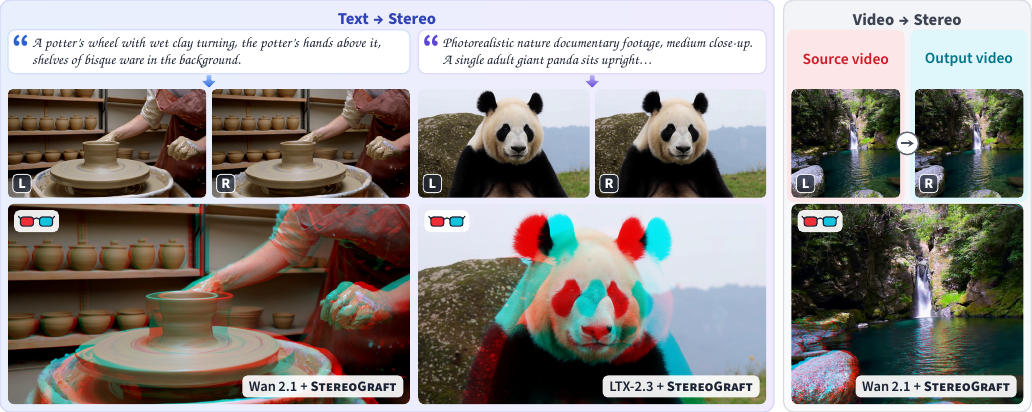}

\vspace{-0.2cm}
\captionof{figure}{\textbf{Stereo video generation and conversion with \method{}.} From left to right: \method{} on Wan~2.1 and on LTX-2.3 (text-to-stereo), and on Wan~2.1 converting a real Stereo4D~\cite{jin2025stereo4d} video. The large panels are red-cyan anaglyphs.}
\label{fig:teaser}
\end{center}

}]

\begin{abstract}
Stereoscopic video generation requires two views that agree on shared surfaces while coherently synthesizing regions visible to only one eye.
We present \method{}{\renewcommand{\thefootnote}{\fnsymbol{footnote}}\footnote{Analogous to a biological \emph{graft}, living tissue transplanted from a \emph{donor} to repair missing regions and grow as one with the host.}}, a training-free method that turns frozen text-to-video models into controllable stereo video generators.
Our key observation is that depth estimated from intermediate video predictions stabilizes early in sampling, before fine appearance details emerge.
This enables us to branch a right view from the left view's ongoing sampling trajectory through depth-guided latent warping, leaving most sampling steps available to synthesize newly visible regions.
To maintain agreement as both views develop, we introduce a donor chain: periodic refreshes align shared surfaces with the evolving left view while preserving the right branch's own predictions in disoccluded regions.
This mechanism supports concurrent sampling without modifying the generator's weights or architecture.
The same approach converts existing videos to stereo through inversion, with direct control over stereo separation in both tasks.
Experiments on Wan~2.1 and LTX-2.3 demonstrate the method's applicability across video backbones.
On Wan~2.1, \method{} achieves the best stereo-quality and right-view image-quality scores among the evaluated methods at all four tested disparity settings in both tasks.
Compared with the closest training-free baseline, it reduces multi-view inconsistency by 18--22\% in real-video conversion, and generates stereo videos from text in less than half the time.
Project page is available at \url{https://www.ibendavid.com/stereograft/}.
\end{abstract}

\vspace{-18pt}
\section{Introduction}
\label{sec:intro}
Stereoscopic video gives viewers a vivid sense of depth and immersion, and consumer headsets now display it natively.
Yet stereo content remains scarce: capturing it requires synchronized cameras with calibrated geometry~\cite{izadimehr2025svd}.
Text-to-video models~\cite{wan2025wan,hacohen2026ltx,kong2024hunyuanvideo} are able to generate realistic and temporally coherent videos from text prompts, but only produce a single viewpoint.
In this work, we turn a pretrained text-to-video model into a stereo video generator without any additional training (\Cref{fig:teaser}).
This eliminates the need for stereo training data and allows our method to carry over to future video generators as they appear.

The challenge is to produce two views that are in perfect agreement on the mutually visible surfaces, while seamlessly generating the content exclusive to each view.
Suppose the left view shows a panda in front of a mountain view, as in the middle frame of \Cref{fig:teaser}.
Moving to the right eye's view reveals part of the mountain that is occluded in the left view.
The panda’s appearance and motion must match across the two views, while the newly visible mountain areas must remain stable over time. 
Warping the left view according to its depth carries visible surfaces to the right viewpoint, but leaves newly exposed regions, or \emph{disocclusions}, empty.
Generating the right view independently fills everything, but lets details that should correspond diverge.
The wider the separation between the views, the larger the disocclusions become.

Most existing methods treat stereo generation as the conversion of a completed monocular video.
Learned converters synthesize the right view directly~\cite{xing2026stereoworld,geyer2025eye2eye} or inpaint the disocclusions of a depth-warped video~\cite{zhao2024stereocrafter,shvetsova2026m2svid,lv2025spatialdreamer}.
They require stereo footage or constructed training pairs, must be retrained to benefit from a newer generator, and do not all let the user choose the stereo separation~\cite{xing2026stereoworld}.
Training-free methods instead reuse frozen generative models~\cite{dai2025svg, shi2026dissolvestereo}.
DissolveStereo~\cite{shi2026dissolvestereo}, the closest method to ours, estimates depth from the finished video and then constructs the right view from its saved sampling trajectory, using attention shared between the views and repeated sampling passes.
As the separation grows and the disocclusions widen, these methods exhibit visible artifacts: smeared or torn fills, missing foreground surfaces, and faded copies of foreground objects in the background they uncover (\Cref{sec:qual}).

\begin{figure*}[t]
\centering
\includegraphics[width=0.95\textwidth]{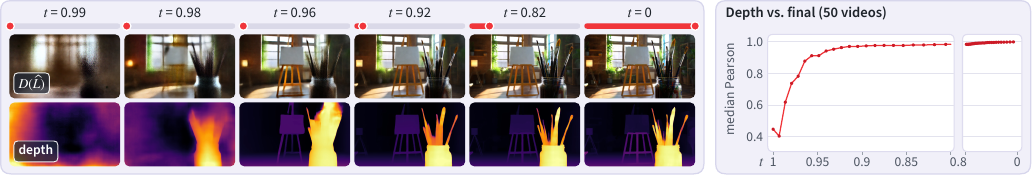}
\caption{\textbf{Depth emerges early.} \textbf{Left:} Decoded clean predictions $D(\widehat L)$ of a video (an artist's studio, with a jar of brushes close to the camera) and their estimated depth. The jar already stands out from the background at $t=0.98$ and the easel at $t=0.96$, while the individual brushes are resolved only around $t=0.92$, in time for the first refresh. These $t$ are high because Wan~2.1's schedule dwells at high noise, yet the coarse layout, which holds most of the video's energy, stands out from noise spread evenly over all scales. \textbf{Right:} Median Pearson correlation between the depth at each $t$ and that of the finished video, over 50 videos.}
\label{fig:traj}
\vspace{-0.4cm}
\end{figure*}

We take a different route.
Rather than converting a finished video, our method, which we call \method{}, branches the right view from the left view's ongoing sampling trajectory (\Cref{fig:overview}).
At the branch, the left view's noisy latent is warped to the right viewpoint according to its disparity, so shared surfaces start from the same partially formed content.
The disocclusions left by the warp start from a guess taken from the neighboring background, and the generator itself, with the same prompt, then completes them in the remaining sampling steps.
The key question is when to branch.
A late branch can rely on accurate depth, but leaves the model few steps to synthesize the disocclusions; an early branch leaves more steps, but must rely on the geometry of a video that has barely begun to form.
As in Latent-Reframe~\cite{zhou2025latent}, which recovers geometry from intermediate video predictions for camera control, we estimate depth from the model's intermediate predictions, and find that it settles after only about a tenth of the sampling steps, long before the video's appearance does (\Cref{fig:traj}).
We can therefore branch early.

An early branch alone, however, does not keep the views consistent.
After branching, the two views are sampled separately, and the same surface can acquire different texture or motion in each.
We therefore refresh the right branch at several later steps.
Each refresh re-estimates depth from the left view's current prediction and re-warps the current left state onto all shared surfaces.
In the disocclusions, where the left view has nothing to contribute, the right branch keeps its own current prediction, re-noised to the current level.
The right branch thus acts as a \emph{donor} of the content it has developed in these regions, passing it from one refresh to the next; we call this sequence of refreshes a \emph{donor chain}.
Shared surfaces stay aligned with the left view as its details form, while disocclusions keep developing rather than being restarted.
Because each refresh needs only the current state of the left view, both views are sampled concurrently by the same frozen generator, without an auxiliary inpainting model or modifications to its attention.

\definecolor{figred}{RGB}{214,58,58}
\definecolor{figcyan}{RGB}{30,160,190}
\definecolor{figyellow}{RGB}{205,155,0}   %
\definecolor{figgreen}{RGB}{80,150,70}
\definecolor{figpurple}{RGB}{130,90,180}

\begin{figure*}[t]
\centering
\includegraphics[width=\textwidth]{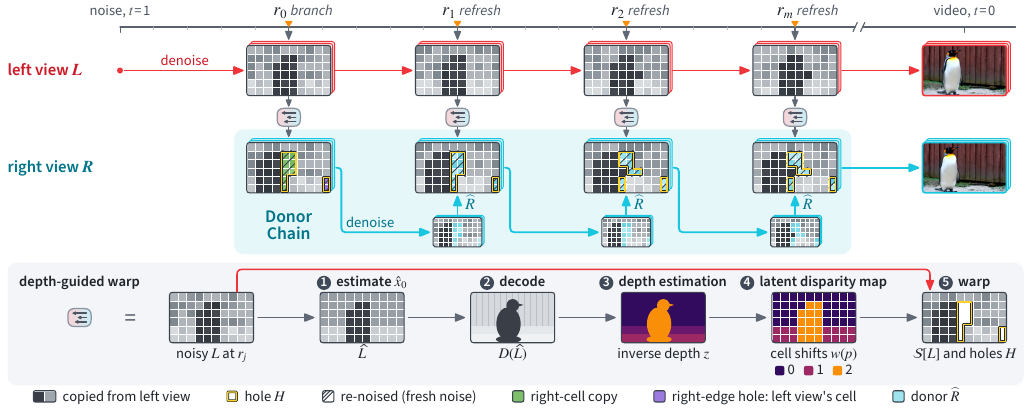}
\caption{\textbf{Overview of \method{}.}
\textbf{Top:} Follow the sampling process from left to right. The left latent $L$ (\textbf{\textcolor{figred}{red}}) is denoised from noise ($t=1$) to video ($t=0$).
At $r_0$, a depth-guided warp branches the right latent $R$ (\textbf{\textcolor{figcyan}{cyan}}), copying shared content from $L$ and leaving holes $H$ (\textbf{\textcolor{figyellow}{yellow outlines}}).
These holes are initialized using the nearest covered cell to their right (\textbf{\textcolor{figgreen}{green}}), or the corresponding left-view cell at the right edge (\textbf{\textcolor{figpurple}{purple}}), and mixed with fresh noise.
Both views then denoise concurrently.
At each refresh $r_1,\dots,r_m$, shared content is updated from $L$, while the right view's clean prediction $\widehat R$ is re-noised and reused in the holes, forming the \emph{donor chain}.
\textbf{Bottom:} The depth-guided warp, applied at the branch and each refresh, estimates the clean latent $\widehat L$ from noisy $L$, decodes $D(\widehat L)$, estimates inverse depth $z$, computes cell shifts $w(p)$, and applies $\mathcal S$ to produce the warped latent $\mathcal S[L]$ with holes $H$.
Grids illustrate individual video latents.}
\vspace{-0.4cm}
\label{fig:overview}
\end{figure*}

The same mechanism converts existing videos to stereo.
We keep the input video as the left view, estimate its depth once, and invert the video into a sampling trajectory from which the right view branches.
In both settings, a single maximum-disparity parameter sets the stereo separation.

We evaluate \method{} on Wan~2.1 and LTX-2.3 for text-to-stereo generation and conversion of real Stereo4D videos~\cite{jin2025stereo4d}.
On Wan~2.1, it achieves the best iSQoE stereo quality~\cite{tamir2025makes}, right-view imaging quality (IQ), and aesthetic quality (AQ) among the compared methods at all four tested disparity settings in both tasks.
For real-video conversion, it also reduces MEt3R multi-view inconsistency~\cite{asim2025met3r} by 18--22\% relative to DissolveStereo adapted to the same backbone.
The advantage is most pronounced at large disparities, where the disocclusions widen: \method{} completes the newly visible regions cleanly, while the baselines produce smeared or torn fills and faded copies of foreground objects (\Cref{sec:qual}).
We further conduct a user study on curated comparisons, showing higher preference rate for \method{} in 3D effect and visual quality.
These gains come with lower generation time: including the left view, Wan~2.1 text-to-stereo takes less than half the runtime of the adapted DissolveStereo on one GPU.
Our contributions are as follows:
\begin{itemize}
    \item A training-free approach to text-to-stereo generation that uses early depth to branch a second view during sampling, allowing both views to develop concurrently within a frozen video generator.
    \item A donor chain for completing the holes exposed by stereo warping, carrying forward the right branch's developing content while keeping shared surfaces aligned.
    \item Evaluation on two video backbones for text-to-stereo generation and real-video conversion, demonstrating improved stereo quality across most settings, cleaner completions, and lower generation cost.
\end{itemize}

\section{Related Work}
\label{sec:related}

\paragraph{Latent Diffusion Models.}
Latent diffusion models~\cite{rombach2021highresolution} generate images in a compressed representation, an approach extended to video by latent video diffusion models~\cite{blattmann2023align,blattmann2023stable}. Recent models such as Wan~2.1~\cite{wan2025wan} and LTX-2.3~\cite{hacohen2026ltx} use transformer backbones~\cite{peebles2023scalable} and flow-matching objectives~\cite{lipman2022flow,liu2022flow,esser2024scaling}. Pretrained generators also support editing through inversion~\cite{song2020denoising,pan2023effective,garibi2024renoise}, masked denoising~\cite{lugmayr2022repaint,avrahami2023blended}, and geometric warping~\cite{hou2024training,you2024nvs}. Latent-Reframe~\cite{zhou2025latent} estimates geometry from an intermediate clean prediction and resamples the re-rendered video. Like Latent-Reframe, we use geometry from intermediate predictions.
We use this geometry to branch and repeatedly align a second view during sampling, while preserving the content it develops in disoccluded regions.

\vspace{-12pt}
\paragraph{Stereoscopic Video Generation.}
Most stereo video methods are trained on stereo or pseudo-stereo data.
StereoCrafter~\cite{zhao2024stereocrafter} and M2SVid~\cite{shvetsova2026m2svid}
learn from stereo videos to inpaint a depth-warped view,
and SpatialDreamer~\cite{lv2025spatialdreamer} and DreamStereo~\cite{huang2026dreamstereo}
train such inpainters on pseudo-stereo pairs from monocular videos.
Eye2Eye~\cite{geyer2025eye2eye} and StereoWorld~\cite{xing2026stereoworld}
generate the second view directly, without warping;
StereoWorld fine-tunes Wan~2.1 on stereo 3D movies.
Stereo World Model~\cite{sun2026stereo} generates both views
from a stereo image pair along a camera trajectory.

Training-free methods, like ours, reuse frozen models.
For images, StereoDiffusion~\cite{wang2024stereodiffusion} estimates depth
from a generated left image, then re-samples the right view with
latent warping and shared self-attention.
SVG~\cite{dai2025svg} and its extension S$^2$VG~\cite{dai2026s} inpaint
depth-warped videos with a frozen video model, and T-SVG~\cite{jin2024t}
fills holes in point-cloud renderings of text-to-video outputs with a video inpainter.
The closest method to ours, DissolveStereo~\cite{shi2026dissolvestereo}, animates an
input image, estimates coarse depth from the finished left video with a
single-step diffusion depth prediction, then samples the right view with
periodic latent warping, shared attention, and repeated sampling passes.
\method{} instead estimates depth during sampling and
re-estimates it at each refresh of its donor chain, so the right view branches
before the left video is complete and both views are sampled together in one
pass, without attention sharing.

\vspace{-0.2cm}

\section{Method}
\label{sec:method}

\method{} turns a frozen text-to-video model into a stereo video generator, without changing its weights or its architecture.
The left view is sampled exactly as an ordinary monocular video would be, and the right view is branched from the left view partway through sampling.
The two views are sampled side by side from the branching point onward.
\Cref{fig:overview} follows this process along the sampling steps; it rests on three components.

\emph{Early depth.}
To create the right view, we need to know how far each surface of the left view shifts, which depends on its depth.
At every sampling step, the model also predicts the clean video, and an off-the-shelf depth estimator can be applied to this prediction.
We find that the resulting depth settles after only a small fraction of the steps, long before the video's appearance does (\Cref{fig:traj}).
The geometry needed for stereo is therefore available while most of the sampling still lies ahead (\Cref{sec:branch}).

\emph{Branching.}
At an early step $r_0$ (step 5 of 50 in our text-to-stereo setting), we estimate depth from the left view's clean prediction and convert it to disparity.
We then shift each cell of the left view's noisy latent by its disparity, forming the right view's latent (\emph{branch} at $r_0$ in \Cref{fig:overview}).
Shared surfaces therefore start from the same content and noise in both views.
The shift also leaves disocclusion holes in the right view.
We fill these holes with a guess taken from the neighboring background, and the video model completes them over the remaining steps.

\emph{Donor chain.}
Once branched, the two views are sampled independently, so details on shared surfaces can gradually drift apart.
We therefore refresh the right view at a few later steps $r_1,\dots,r_m$ (steps 10, 15 and 20 of 50; \emph{refresh} at $r_1, r_2, r_m$ in \Cref{fig:overview}).
Each refresh re-estimates depth from the left view and copies its shifted latent cells onto the right view latent again.
In the holes, the refresh keeps what the right view has generated so far, by re-using its own clean prediction.
The right view thus acts as the \emph{donor} of its own disocclusions, and the sequence of refreshes forms a \emph{donor chain}.
After the last refresh, both views complete sampling independently.
Each refresh needs only the current state of the left view, so the two views can be sampled concurrently, in a single batch or on two GPUs.

\Cref{sec:prelim} reviews stereo geometry and flow matching.
\Cref{sec:branch} examines how early depth becomes usable.
\Cref{sec:donor} details the warp, the initialization of the holes, and the donor chain.
Finally, \Cref{sec:v2s} adapts our method to converting an existing video to stereo.

\subsection{Preliminaries}
\label{sec:prelim}

\paragraph{Stereo geometry.}
We consider a rectified stereo pair whose cameras share the same intrinsics and are separated by a horizontal baseline $B$.
Corresponding scene points then lie on the same image row, and their horizontal displacement, or \emph{disparity}, is
\vspace{-8pt}
\begin{equation}
\delta = c_L-c_R = \frac{fB}{Z},
\label{eq:delta}
\end{equation}
where $c_L$ and $c_R$ are the point's columns in the left and right images, $f$ is the focal length, and $Z$ is the scene depth.
A point at column $c_L$ in the left view thus appears at $c_R=c_L-\delta$ in the right view: every point at finite depth shifts left, and closer points shift more.
The viewpoint change also exposes surfaces hidden in the left view, we call these newly visible regions \emph{disocclusions}.

\vspace{-12pt}
\paragraph{Latent flow matching.}
Our video backbones operate in the latent space of an autoencoder: an encoder $E$ and a decoder $D$ map between videos and a spatiotemporal latent grid with spatial downsampling factor $s$.

A latent flow-matching model~\cite{lipman2022flow,liu2022flow} maps an \textit{easy-to-sample} source distribution, usually a standard Gaussian, to the distribution of data latents by integrating a learned velocity field.
Its training path interpolates between a clean latent $x_0$ and independent noise $\epsilon\sim\mathcal N(0,\mathbf I)$:
\begin{equation}
x_t = (1-t)x_0+t\epsilon,\qquad t\in[0,1],
\label{eq:interp}
\end{equation}
and the network $v_\theta(x_t,t)$ is trained to predict the velocity $\epsilon-x_0$ of this interpolant.
In practice, $v_\theta$ is also conditioned on inputs such as a text prompt, we omit this conditioning from our notation.

\noindent{}Sampling integrates the corresponding ODE from noise at $t=1$ to data at $t=0$ over a decreasing schedule $1=t_N>t_{N-1}>\dots>t_0=0$.
Writing $x_k := x_{t_k}$, an Euler step is
\begin{equation}
x_{k-1} = x_k-(t_k-t_{k-1})\,v_\theta(x_k,t_k).
\label{eq:euler}
\end{equation}
At any intermediate state, the velocity prediction also gives an estimate of the clean latent,
\begin{equation}
\hat{x}_0 = x_t-t\,v_\theta(x_t,t).
\label{eq:x0}
\end{equation}

\vspace{-5pt}
\subsection{Depth Emerges Early In Sampling}
\label{sec:branch}

We find that depth estimated from intermediate clean predictions
stabilizes early enough to guide stereo branching.
At intermediate sampling steps, we decode the predicted clean
left latent $\hat{x}_0$ (\cref{eq:x0}), denoted $\widehat L$,
and estimate the depth of $D(\widehat L)$ with an off-the-shelf
depth model~\cite{lin2025depth}.
We measure stability using the Pearson correlation between
intermediate and final inverse-depth estimates.
Pearson correlation is invariant to positive affine changes
in inverse depth, matching the scale-and-shift invariance of
the disparity normalization in \cref{eq:disp}.
The final estimate serves as a convergence reference,
rather than ground-truth depth.
Over 50 Wan~2.1 sampling trajectories of 50 steps each,
the median correlation reaches 0.88 after the first 10\%
of the steps and 0.96 after the first 20\%
(\Cref{fig:traj}).

This observation agrees with prior work showing that diffusion
models establish coarse layout before fine
details~\cite{balaji2022ediff,issachar2026dype}, and that
intermediate video predictions provide geometry for camera
control~\cite{zhou2025latent}.
In \Cref{fig:traj}, the jar is distinguished from the background
at $t=0.98$ and the easel at $t=0.96$, while individual brushes
become resolved around $t=0.92$.
Local boundaries can therefore continue to change even when
global depth correlation is high.

At each warp, we estimate depth from the current clean left
prediction, so the geometry comes from the same stage of
sampling as the latents being warped.
We re-estimate it at later refreshes to incorporate changes
in scene structure.
In the depth-strategy ablation (\Cref{tab:t2s_depth}),
this approach yields lower MEt3R than dissolved final-video
depth, with nearly identical iSQoE; dissolved depth gives
slightly higher IQ and TF.
This comparison evaluates the complete depth strategies:
the estimator and update timing change together.

Early depth estimation allows the right view to branch before
the left video is complete, whereas DissolveStereo estimates
depth from the finished video~\cite{shi2026dissolvestereo}.
In our Wan~2.1 text-to-stereo benchmark on one NVIDIA L40S,
\method{} takes 446.1\,s per stereo video, compared with
984.5\,s for DissolveStereo (\Cref{sec:cost}).

\subsection{Stereo Branching and the Donor Chain}
\label{sec:donor}
\Cref{sec:branch} showed that the depth of the left view is available early in sampling.
We use this depth to create the right view partway through sampling: we shift the left latents by their disparity to form the right latents, and let the video model fill in the regions that the shift leaves empty.
Both views then continue sampling side by side in the same batch.
Because the two views can drift apart as sampling continues, we repeat the shift at later steps, each time keeping what the right view has generated in empty regions.

We denote the noisy left and right latents $L$ and $R$, and their predicted clean latents (\cref{eq:x0}) $\widehat L$ and $\widehat R$.
Each latent is a grid over space and time, for a grid location $p$, $L(p)$ is the vector of all latent channels at that location.
We apply each warp right after a sampling step.
In the equations below, $t$ is the noise level reached by that step, and $\widehat L$ and $\widehat R$ are the clean predictions the model made while taking it.
We omit step indices for readability.

\vspace{-12pt}
\paragraph{From depth to disparity.}
By \cref{eq:delta}, disparity is proportional to inverse depth, but depth estimated from a single view is known only up to scale and shift.
We therefore fix the mapping by placing the farthest surface at zero disparity and the nearest at a user-chosen maximum disparity $d_{\max}$, in pixels:
\begin{equation}
\delta(u)=d_{\max}\frac{z(u)-z_{\min}}{z_{\max}-z_{\min}},
\label{eq:disp}
\end{equation}
where $u$ indexes a pixel and frame, and $z_{\min}$ and $z_{\max}$ are taken over the whole clip to keep the mapping consistent across frames. If $z$ is constant, we set the disparity to zero.

\vspace{-12pt}
\paragraph{Warping shared content.}
Next, we move each left latent cell to its position in the right view.
Since the latent grid is coarser than the video, we first match each latent frame to the decoded frame at the same relative position in time.
We then read the disparity at the center $u_p$ of each latent cell, using bilinear sampling.
A latent cell spans $s$ pixels in width, so we divide by $s$ and round to get a shift in whole cells, $w(p)=\mathrm{round}(\delta(u_p)/s)$.

The cell moves $w(p)$ columns to the left, carrying its full noisy latent vector.
Cells that move outside the frame are dropped.
When several cells land on the same position, the one with the largest shift wins, since it belongs to the nearest surface and hides the others.

We denote this forward warp by $\mathcal S$, and the set of right-view cells that it leaves empty by $H$; we call these cells \emph{holes}.
Every other cell is copied from the warped left latent:
\begin{equation}
R(p)\leftarrow\mathcal S[L](p),\qquad p\notin H.
\label{eq:shift}
\end{equation}
Shared surfaces therefore take both their content and their noise from the left view.
The holes roughly match the disocclusions, at the resolution of the latent grid, and the video model fills them in.

\vspace{-12pt}
\paragraph{Initializing the right branch.}
At the first warp, the holes are empty, so they need a starting guess.
In the right view, a hole opens just to the right of a nearer object, so the nearest covered cell to its right usually shows background.
We use that cell as the guess.
For a hole $p$, let $\rho(p)$ be the nearest covered cell to its right in the same row and latent frame, and let $b(p)=\mathcal S[\widehat L](\rho(p))$ be the warped clean prediction there.
If there is no such cell, as near the right edge of the image, we use $b(p)=\widehat L(p)$.
We then bring the guess to the current noise level, as in \cref{eq:interp}:
\begin{equation}
R(p)\leftarrow(1-t)b(p)+t\epsilon(p),\qquad p\in H,
\label{eq:branch}
\end{equation}
with independent noise $\epsilon(p)\sim\mathcal N(0,\mathbf I)$ for each hole.
From here, both views continue sampling with the same prompt.

\vspace{-12pt}
\paragraph{Donor chain.}
After the branch, the two views are sampled independently, so shared surfaces can drift apart in appearance or motion.
We therefore refresh the right view at several later steps.
At each refresh, we re-estimate depth from the current left prediction, recompute $\mathcal S$ and $H$, and copy the left latents into the covered cells again using \cref{eq:shift}.
The holes, however, already contain content that the right view has started to generate, and that we want to keep.
We therefore take the right view's own clean prediction from before the refresh and bring it to the current noise level:
\begin{equation}
R(p)\leftarrow(1-t)\widehat R(p)+t\epsilon(p),\qquad p\in H,
\label{eq:rewarp}
\end{equation}
with fresh, independent noise for every cell and refresh.
The right view thus acts as the \emph{donor} for its own holes: it carries forward what it has generated in the disoccluded regions, while the left view keeps the shared surfaces in sync.

The first warp creates the branch after $r_0$ sampling steps,
and refreshes follow after $r_1,\dots,r_m$ steps, where
$r_0<r_1<\dots<r_m$.
The corresponding
noise levels are $t_{N-r_0}>\dots>t_{N-r_m}$.
Because depth is re-estimated at each refresh, the set of holes can change.
A cell that becomes a hole takes the donor's prediction at the same position, and a cell that becomes covered takes the warped left latent.
After the last refresh at $r_m$, the right view finishes sampling with no further warps.
Each refresh uses only the current state of the two views, so they can be sampled at the same time; the only extra cost is decoding and depth estimation at the warp steps.
\Cref{sec:supp_branch} examines how branch timing, the last refresh, and refresh frequency affect quality and computation.

\vspace{-12pt}
\paragraph{Boundary padding.}
A latent cell covers a whole patch of pixels, so a cell whose center lies on the background may still contain part of a foreground edge.
Such a cell moves with the background and can leave a sliver of foreground next to a hole.
To remove these remnants, we can optionally grow $H$ by $P$ cells to the right at each refresh, apply \cref{eq:rewarp} to this larger set, and copy from the left view only outside it.
The donor then repaints the boundary, at the cost of regenerating some content that was originally covered.
We leave the initial warp unpadded. \Cref{fig:padding} shows the effect of padding at refreshes.

\subsection{Video-to-Stereo Conversion}
\label{sec:v2s}

Our method can also convert an existing video into stereo.
In this setting, the input video $V$ serves as the left view, and only the right view is generated.
Branching, however, needs the left view's sampling trajectory, and an existing video has none.
We therefore recover one by inversion: starting from the clean latent $E(V)$, we run the sampler backward, from data toward noise.

We approximately invert the Euler updates using two fixed-point iterations per step~\cite{pan2023effective}.
We stop inverting once we reach the branching step $r_0$.
Along the way, we keep the states at the refresh steps $r_1,\dots,r_m$, which the later refreshes will need.

From there, branching follows \cref{sec:donor}, with three changes.
First, depth is estimated only once, directly from $V$.
Since the left view is given and does not change, the disparity map and the set of holes stay fixed throughout the donor chain.
Second, at the first warp, the background guess in \cref{eq:branch} uses the clean input latent $E(V)$ in place of the prediction $\widehat L$.
Third, at each refresh, the left latent copied by \cref{eq:shift} is the inverted state at that step, while the holes are still filled from the right view's prediction using \cref{eq:rewarp}.
\Cref{sec:supp_v2s} details the inversion, and \mbox{Appendix~\Cref{tab:supp_v2s_procedure}} summarizes the conversion procedure.

\begin{table}[t]
\centering
\footnotesize
\setlength{\tabcolsep}{1.8pt}
\renewcommand{\arraystretch}{0.94}
\caption{\textbf{Text-to-stereo comparison.} Scores average 100 prompts. Settings specify the maximum disparity $d_{\max}$ as a percentage of frame width. DissolveStereo$^\dagger$ denotes our adaptation of DissolveStereo on Wan~2.1; other baselines use their released backbones. \rankkey{}}
\label{tab:t2s_baselines}
\vspace{-0.2cm}
\begin{tabular*}{\columnwidth}{@{\extracolsep{\fill}}lcccccc}
\toprule
 & iSQoE$\downarrow$ & MEt3R$\downarrow$ & CLIP-F$\uparrow$ & IQ$\uparrow$ & TF$\uparrow$ & AQ$\uparrow$ \\
\midrule
\multicolumn{7}{@{}l}{\emph{Disparity 16\% of width}} \\
DissolveStereo & 0.6828 & 12.326 & 96.16 & 0.622 & 0.970 & 0.521 \\
SVG & 0.7737 & 12.098 & 94.84 & 0.637 & 0.990 & 0.478 \\
StereoCrafter & 0.7934 & 22.466 & 88.81 & 0.582 & \rone{0.993} & 0.462 \\
DissolveStereo$^\dagger$ & \rtwo{0.6731} & \rone{7.925} & \rone{97.48} & \rtwo{0.666} & 0.990 & \rtwo{0.538} \\
\method{} & \rone{0.6627} & \rtwo{8.140} & \rtwo{97.46} & \rone{0.667} & \rtwo{0.991} & \rone{0.550} \\
\midrule
\multicolumn{7}{@{}l}{\emph{Disparity 20\% of width}} \\
DissolveStereo & 0.6921 & 13.288 & 95.69 & 0.612 & 0.970 & 0.515 \\
SVG & 0.7827 & 13.648 & 94.08 & 0.639 & 0.989 & 0.473 \\
StereoCrafter & 0.8051 & 27.345 & 86.99 & 0.562 & \rone{0.993} & 0.442 \\
DissolveStereo$^\dagger$ & \rtwo{0.6805} & \rone{8.751} & \rtwo{97.14} & \rtwo{0.659} & \rtwo{0.990} & \rtwo{0.537} \\
\method{} & \rone{0.6682} & \rtwo{9.186} & \rone{97.21} & \rone{0.666} & \rtwo{0.990} & \rone{0.548} \\
\midrule
\multicolumn{7}{@{}l}{\emph{Disparity 24\% of width}} \\
DissolveStereo & 0.7012 & 14.412 & 95.28 & 0.605 & 0.971 & 0.505 \\
SVG & 0.7893 & 15.539 & 93.31 & 0.627 & 0.989 & 0.461 \\
StereoCrafter & 0.8137 & 33.613 & 84.22 & 0.521 & \rone{0.993} & 0.411 \\
DissolveStereo$^\dagger$ & \rtwo{0.6902} & \rone{9.673} & \rtwo{96.88} & \rtwo{0.657} & \rtwo{0.990} & \rtwo{0.532} \\
\method{} & \rone{0.6749} & \rtwo{10.007} & \rone{97.01} & \rone{0.659} & \rtwo{0.990} & \rone{0.547} \\
\midrule
\multicolumn{7}{@{}l}{\emph{Disparity 30\% of width}} \\
DissolveStereo & 0.7133 & 16.153 & 94.53 & 0.595 & 0.971 & 0.495 \\
SVG & 0.7983 & 18.063 & 92.06 & 0.618 & 0.988 & 0.453 \\
StereoCrafter & 0.8226 & 42.416 & 80.55 & 0.459 & \rone{0.994} & 0.375 \\
DissolveStereo$^\dagger$ & \rtwo{0.6983} & \rone{10.669} & \rtwo{96.42} & \rtwo{0.652} & \rtwo{0.990} & \rtwo{0.527} \\
\method{} & \rone{0.6824} & \rtwo{10.946} & \rone{96.62} & \rone{0.661} & \rtwo{0.990} & \rone{0.543} \\
\bottomrule
\end{tabular*}
\vspace{-0.4cm}
\end{table}

\section{Experiments}
\label{sec:experiments}
 
We evaluate \method{} on text-to-stereo generation and video-to-stereo conversion with Wan~2.1 and LTX-2.3.
We compare with training-free and stereo-trained baselines using automatic metrics, a user study, and visual comparisons.
We also measure runtime and computation and examine how depth estimation and boundary padding affect the results.

\subsection{Experimental Setup}
\label{sec:exp_setup}

\paragraph{Benchmarks.}
For text-to-stereo, we use 100 prompts per backbone
and disparity setting.
Wan~2.1 generates left videos at $832\times480$ with 81 frames,
while LTX-2.3 generates them at $768\times512$ with 49 frames.
For video-to-stereo, we use 50 clips from the Stereo4D
test set~\cite{jin2025stereo4d}, at $512\times512$ with 81 frames,
and keep each clip as the left view.

\vspace{-12pt}
\paragraph{Baselines.}
We compare \method\ with two training-free methods, SVG~\cite{dai2025svg} and DissolveStereo~\cite{shi2026dissolvestereo}, and two methods trained on stereo video, StereoCrafter~\cite{zhao2024stereocrafter} and StereoWorld~\cite{xing2026stereoworld}.
SVG, StereoCrafter, and StereoWorld convert a monocular video to stereo, so we run their released models on the same left videos as our method.
DissolveStereo, the closest method to ours, works differently: it animates the first frame with its own video model, so its scene and motion can differ from ours.
To compare with it directly, we also adapt it to Wan~2.1 and run it on our left videos.
We call this version DissolveStereo$^\dagger$.

\vspace{-12pt}

\paragraph{Metrics.}
We measure stereo quality with iSQoE~\cite{tamir2025makes} and the inconsistency between the two views with MEt3R~\cite{asim2025met3r}.
CLIP-F measures the similarity between corresponding left and right frames.
For the right view, we report three VBench~\cite{huang2023vbench} scores: imaging quality (IQ), temporal flickering (TF), and aesthetic quality (AQ).
Framewise scores use 16 sampled frames, averaged within each video and then across videos.
Tables scale MEt3R and CLIP-F by 100.

\vspace{-12pt}
\paragraph{Implementation details.}
We use maximum disparities of 16, 20, 24, and 30\% of the frame width for the main Wan~2.1 comparisons.
The LTX-2.3 comparison also includes 12\%. StereoWorld has no disparity control, so we match its output parallax in a separate comparison.
We estimate depth with Depth Anything~3~\cite{lin2025depth}.
On Wan~2.1, text-to-stereo uses 50 sampling steps.
The first warp follows step 5 and the refreshes follow steps 10, 15, and 20, which we write as $5\to10\to15\to20$; steps are counted from noise to video.
Video-to-stereo uses 100 steps and the schedule $30\to40\to\cdots\to80$.
We use boundary padding $P=1$ unless stated otherwise. 

\vspace{-12pt}
\paragraph{Additional evaluation details.}
The evaluation protocol is in \cref{sec:supp_protocol}, baseline configurations in \cref{sec:supp_baselines}, metric aggregation in \cref{sec:supp_metrics}, and sampling schedules for both backbones in \cref{sec:supp_settings}.

\subsection{Quantitative Evaluation}
\label{sec:exp_quant}
\begin{table}[t]
\centering
\footnotesize
\setlength{\tabcolsep}{1.8pt}
\renewcommand{\arraystretch}{0.94}
\caption{\textbf{Video-to-stereo on Stereo4D.} Scores average 50 clips at four maximum disparity settings $d_{\max}$, expressed as percentages of frame width. DissolveStereo$^\dagger$ denotes our adaptation of DissolveStereo on Wan~2.1. \rankkey{}}
\label{tab:v2s_baselines}
\vspace{-0.2cm}
\begin{tabular*}{\columnwidth}{@{\extracolsep{\fill}}lcccccc}
\toprule
 & iSQoE$\downarrow$ & MEt3R$\downarrow$ & CLIP-F$\uparrow$ & IQ$\uparrow$ & TF$\uparrow$ & AQ$\uparrow$ \\
\midrule
\multicolumn{7}{@{}l}{\emph{Disparity 16\% of width}} \\
DissolveStereo & 0.7707 & 14.496 & 94.27 & 0.561 & 0.931 & 0.441 \\
SVG & 0.7831 & 9.678 & 95.37 & 0.580 & \rone{0.986} & 0.511 \\
StereoCrafter & 0.7901 & 16.950 & 90.34 & 0.561 & 0.984 & 0.503 \\
DissolveStereo$^\dagger$ & \rtwo{0.7030} & \rtwo{6.178} & \rtwo{97.27} & \rtwo{0.594} & \rone{0.986} & \rtwo{0.529} \\
\method{} & \rone{0.6972} & \rone{4.886} & \rone{97.72} & \rone{0.595} & \rone{0.986} & \rone{0.536} \\
\midrule
\multicolumn{7}{@{}l}{\emph{Disparity 20\% of width}} \\
DissolveStereo & 0.7743 & 15.174 & 93.82 & 0.554 & 0.932 & 0.441 \\
SVG & 0.7920 & 11.042 & 94.95 & 0.578 & \rone{0.986} & 0.499 \\
StereoCrafter & 0.7967 & 20.345 & 89.20 & 0.565 & 0.983 & 0.482 \\
DissolveStereo$^\dagger$ & \rtwo{0.7081} & \rtwo{6.833} & \rtwo{96.79} & \rtwo{0.591} & \rone{0.986} & \rtwo{0.527} \\
\method{} & \rone{0.7022} & \rone{5.324} & \rone{97.37} & \rone{0.593} & \rone{0.986} & \rone{0.531} \\
\midrule
\multicolumn{7}{@{}l}{\emph{Disparity 24\% of width}} \\
DissolveStereo & 0.7779 & 16.198 & 93.33 & 0.551 & 0.932 & 0.435 \\
SVG & 0.7966 & 12.131 & 94.41 & 0.573 & \rone{0.986} & 0.502 \\
StereoCrafter & 0.8029 & 23.261 & 88.33 & 0.562 & 0.982 & 0.471 \\
DissolveStereo$^\dagger$ & \rtwo{0.7115} & \rtwo{7.053} & \rtwo{96.51} & \rtwo{0.587} & \rone{0.986} & \rtwo{0.521} \\
\method{} & \rone{0.7058} & \rone{5.590} & \rone{97.10} & \rone{0.589} & \rone{0.986} & \rone{0.530} \\
\midrule
\multicolumn{7}{@{}l}{\emph{Disparity 30\% of width}} \\
DissolveStereo & 0.7829 & 17.364 & 92.85 & 0.539 & 0.932 & 0.428 \\
SVG & 0.8045 & 14.044 & 93.37 & 0.573 & \rone{0.986} & 0.491 \\
StereoCrafter & 0.8109 & 29.294 & 85.81 & 0.557 & 0.983 & 0.444 \\
DissolveStereo$^\dagger$ & \rtwo{0.7194} & \rtwo{7.854} & \rtwo{95.61} & \rtwo{0.582} & \rone{0.986} & \rtwo{0.518} \\
\method{} & \rone{0.7135} & \rone{6.475} & \rone{96.81} & \rone{0.588} & \rone{0.986} & \rone{0.525} \\
\bottomrule
\end{tabular*}
\vspace{-0.2cm}
\end{table}

\paragraph{Text-to-stereo.}
\Cref{tab:t2s_baselines} compares \method{} with the baselines on text-to-stereo generation.
Our method achieves the best iSQoE, IQ, and AQ at all four disparity settings.
Notably, its iSQoE advantage over DissolveStereo$^\dagger$ grows with disparity, from 0.010 at 16\% to 0.016 at 30\%, as the disocclusions become larger.
DissolveStereo$^\dagger$ has lower MEt3R at every setting, by 3--5\%, while CLIP-F differs by at most 0.20, and both methods have far lower MEt3R than the other baselines.
Overall, \method{} produces better stereo and better-looking right views, at the cost of slightly lower measured consistency than DissolveStereo$^\dagger$.

\vspace{-12pt}
\paragraph{Video-to-stereo.}
\Cref{tab:v2s_baselines} evaluates the conversion of real Stereo4D videos.
Here, \method{} achieves the best iSQoE, MEt3R, CLIP-F, IQ, and AQ at every setting, and lowers MEt3R by 18--22\% relative to DissolveStereo$^\dagger$.

\begin{table*}[t]
\centering
\footnotesize
\setlength{\tabcolsep}{1.8pt}
\renewcommand{\arraystretch}{0.94}
\caption{\textbf{Stereo generation and conversion on LTX-2.3.} Both methods use the same left videos. The five $d_{\max}$ settings are percentages of frame width. Text-to-stereo scores average all 100 prompts. For conversion, we score only clips where both methods shift at least one 32-pixel latent cell. MEt3R and CLIP-F are scaled by 100. \rankkeyfirst{}}
\label{tab:ltx_dissolve}
\begin{minipage}[t]{0.488\textwidth}
\centering
\textsc{Text-to-stereo}: 100 prompts\\[2pt]
\begin{tabular*}{\linewidth}{@{\extracolsep{\fill}}lcccccc}
\toprule
 & iSQoE$\downarrow$ & MEt3R$\downarrow$ & CLIP-F$\uparrow$ & IQ$\uparrow$ & TF$\uparrow$ & AQ$\uparrow$ \\
\midrule
\multicolumn{7}{@{}l}{\emph{Disparity 12\% of width}} \\
DissolveStereo$^\dagger$ & 0.6823 & 8.912 & \rone{97.71} & 0.638 & 0.965 & 0.507 \\
\method{} & \rone{0.6733} & \rone{7.970} & 97.47 & \rone{0.641} & \rone{0.966} & \rone{0.509} \\
\midrule
\multicolumn{7}{@{}l}{\emph{Disparity 16\% of width}} \\
DissolveStereo$^\dagger$ & 0.6814 & 9.541 & 97.01 & 0.635 & 0.965 & 0.503 \\
\method{} & \rone{0.6813} & \rone{9.025} & \rone{97.03} & \rone{0.638} & \rone{0.966} & \rone{0.509} \\
\midrule
\multicolumn{7}{@{}l}{\emph{Disparity 20\% of width}} \\
DissolveStereo$^\dagger$ & 0.6954 & 9.719 & 97.16 & 0.635 & 0.965 & 0.502 \\
\method{} & \rone{0.6887} & \rone{9.568} & \rone{97.71} & \rone{0.636} & \rone{0.966} & \rone{0.509} \\
\midrule
\multicolumn{7}{@{}l}{\emph{Disparity 24\% of width}} \\
DissolveStereo$^\dagger$ & 0.6952 & 11.359 & \rone{96.87} & 0.633 & 0.965 & 0.502 \\
\method{} & \rone{0.6940} & \rone{10.571} & \rone{96.87} & \rone{0.635} & \rone{0.966} & \rone{0.506} \\
\midrule
\multicolumn{7}{@{}l}{\emph{Disparity 30\% of width}} \\
DissolveStereo$^\dagger$ & 0.7011 & 11.813 & \rone{96.57} & 0.629 & 0.965 & 0.500 \\
\method{} & \rone{0.7002} & \rone{10.965} & 96.53 & \rone{0.635} & \rone{0.966} & \rone{0.505} \\
\bottomrule
\end{tabular*}
\end{minipage}
\hfill
\begin{minipage}[t]{0.488\textwidth}
\centering
\textsc{Video-to-stereo}: Stereo4D clips on which both rows shift\\[2pt]
\begin{tabular*}{\linewidth}{@{\extracolsep{\fill}}lcccccc}
\toprule
 & iSQoE$\downarrow$ & MEt3R$\downarrow$ & CLIP-F$\uparrow$ & IQ$\uparrow$ & TF$\uparrow$ & AQ$\uparrow$ \\
\midrule
\multicolumn{7}{@{}l}{\emph{Disparity 12\% of width}} \\
DissolveStereo$^\dagger$ & \rone{0.6858} & 2.721 & \rone{98.53} & 0.587 & \rone{0.987} & 0.519 \\
\method{} & 0.6873 & \rone{2.641} & 98.52 & \rone{0.589} & \rone{0.987} & \rone{0.519} \\
\midrule
\multicolumn{7}{@{}l}{\emph{Disparity 16\% of width}} \\
DissolveStereo$^\dagger$ & 0.6971 & 4.735 & 97.11 & 0.582 & 0.984 & \rone{0.517} \\
\method{} & \rone{0.6961} & \rone{4.267} & \rone{97.67} & \rone{0.583} & \rone{0.987} & 0.514 \\
\midrule
\multicolumn{7}{@{}l}{\emph{Disparity 20\% of width}} \\
DissolveStereo$^\dagger$ & \rone{0.7045} & 5.692 & 97.15 & 0.581 & 0.984 & 0.514 \\
\method{} & \rone{0.7045} & \rone{5.112} & \rone{97.23} & \rone{0.587} & \rone{0.987} & \rone{0.516} \\
\midrule
\multicolumn{7}{@{}l}{\emph{Disparity 24\% of width}} \\
DissolveStereo$^\dagger$ & 0.7122 & 6.572 & 96.73 & \rone{0.579} & 0.980 & 0.511 \\
\method{} & \rone{0.7099} & \rone{6.433} & \rone{96.91} & \rone{0.579} & \rone{0.982} & \rone{0.515} \\
\midrule
\multicolumn{7}{@{}l}{\emph{Disparity 30\% of width}} \\
DissolveStereo$^\dagger$ & 0.7170 & 7.187 & 95.82 & 0.578 & 0.977 & 0.506 \\
\method{} & \rone{0.7151} & \rone{6.801} & \rone{96.36} & \rone{0.579} & \rone{0.981} & \rone{0.513} \\
\bottomrule
\end{tabular*}
\end{minipage}
\end{table*}

\begin{table}[t]
\centering
\footnotesize
\setlength{\tabcolsep}{1.8pt}
\renewcommand{\arraystretch}{0.94}
\caption{\textbf{StereoWorld at matched parallax.} StereoWorld has no disparity control. We choose $d_{\max}$ for \method{} to match the parallax in StereoWorld's output. Scores average 100 generated videos for text-to-stereo or 50 real clips for conversion. For StereoWorld text-to-stereo, we also average over two seeds for its second pass. MEt3R and CLIP-F are scaled by 100. \rankkeyfirst{}}
\label{tab:stereoworld}
\begin{tabular*}{\columnwidth}{@{\extracolsep{\fill}}lcccccc}
\toprule
 & iSQoE$\downarrow$ & MEt3R$\downarrow$ & CLIP-F$\uparrow$ & IQ$\uparrow$ & TF$\uparrow$ & AQ$\uparrow$ \\
\midrule
\multicolumn{7}{@{}l}{\emph{Text-to-stereo}} \\
StereoWorld & 0.6415 & 3.047 & 98.69 & 0.679 & \rone{0.991} & 0.538 \\
\method{} & \rone{0.6356} & \rone{2.572} & \rone{99.26} & \rone{0.680} & \rone{0.991} & \rone{0.555} \\
\midrule
\multicolumn{7}{@{}l}{\emph{Video-to-stereo}} \\
StereoWorld & 0.6991 & 5.156 & 97.29 & \rone{0.600} & \rone{0.987} & 0.530 \\
\method{} & \rone{0.6881} & \rone{3.060} & \rone{98.55} & \rone{0.600} & 0.986 & \rone{0.536} \\
\bottomrule
\end{tabular*}
\end{table}

\begin{figure}[t]
\centering
\includegraphics[width=0.80\columnwidth]{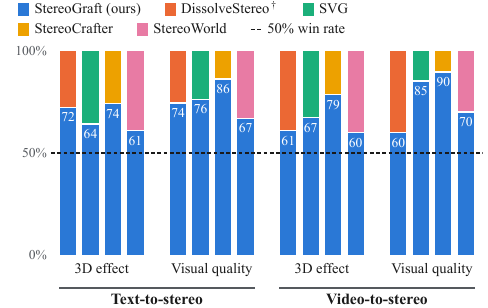}
\caption{\textbf{User study.} Participants watched pairs of stereo videos in a VR headset and chose the one with the better 3D effect and the one with the better overall visual quality. Each bar shows the share of decided answers that prefer \method{} over baselines.}
\label{fig:user_study}
\vspace{-0.3cm}
\end{figure}

\input{figures/fig_qual_t2s}
\input{figures/fig_qual_v2s}

\vspace{-12pt}
\paragraph{LTX-2.3.}
\Cref{tab:ltx_dissolve} compares \method{} with DissolveStereo$^\dagger$ using the same left videos.
For text-to-stereo, \method{} improves iSQoE, MEt3R, and all three right-view VBench scores at every disparity setting.
For video-to-stereo, we score clips on which both methods shift at least one latent cell.
MEt3R improves at all five settings, and CLIP-F and TF improve from 16 to 30\%.
Our iSQoE improves at 16, 24, and 30\%, ties at 20\%, and is slightly higher at 12\%.

\vspace{-12pt}
\paragraph{StereoWorld at matched parallax.}
On Wan~2.1, we set $d_{\max}$ to match the parallax StereoWorld produces.
At this matched parallax, \method{} improves iSQoE, MEt3R, CLIP-F, and AQ on both tasks (\cref{tab:stereoworld}).
For text-to-stereo, IQ is slightly higher and TF ties. For conversion, IQ ties and StereoWorld has slightly higher TF.

\vspace{-12pt}
\paragraph{User study.}
\label{sec:user_study}
To complement the automatic metrics, we conduct a user study with 40 participants, comparing \method\ to baselines on text-to-stereo generation and video-to-stereo conversion.
In 24 blind trials on curated samples, three per baseline and task, the participants were asked to compare \method{} with DissolveStereo$^\dagger$, SVG, StereoCrafter, and StereoWorld, with the same left video in both results. The participants were given a VR headset showing the videos.
For each pair, participants chose the result with the better 3D effect and the one with the better overall visual quality, or answered that they could not decide.
As \cref{fig:user_study} shows, they preferred \method{} over every baseline on both questions, in 60--79\% of the decided answers for 3D effect and in 60--90\% for visual quality.
\Cref{sec:supp_user_study} gives the full user-study protocol.

\vspace{-12pt}
\paragraph{Efficiency.}
\label{sec:cost}
\begin{table}[t]
\centering
\footnotesize
\setlength{\tabcolsep}{2pt}
\renewcommand{\arraystretch}{0.94}
\caption{\textbf{Text-to-stereo runtime and computation.}
Wan~2.1 at $d_{\max}=16\%$ on one NVIDIA L40S GPU.
Times average 10 prompts, excluding loading and warm-up.
Totals include left-view generation and report mean $\pm$ standard deviation.
The stereo stage measures time from left-view to right-view completion.
\rankkey{}}
\label{tab:t2s_cost}
\vspace{-0.2cm}
\begin{tabular*}{\columnwidth}{@{\extracolsep{\fill}}lcccc@{}}
\toprule
Method & \shortstack{Left view\\(s)} & \shortstack{Stereo stage\\(s)$\downarrow$} & Total (s)$\downarrow$ & PFLOPs$\downarrow$ \\
\midrule
\multicolumn{5}{@{}l}{\emph{One NVIDIA L40S}} \\
DissolveStereo$^\dagger$ & 211.3 & 773.3 & 984.5\,$\pm$\,1.9 & 130.4 \\
StereoWorld~\cite{xing2026stereoworld} & 211.3 & \rtwo{614.1} & \rtwo{825.4\,$\pm$\,2.1} & \rtwo{126.4} \\
\method{} & 211.3 & \rone{234.8} & \rone{446.1\,$\pm$\,2.6} & \rone{55.4} \\
\bottomrule
\end{tabular*}
\vspace{-0.1cm}
\end{table}

\Cref{tab:t2s_cost} reports text-to-stereo runtime and computation on NVIDIA L40S GPUs.
On one GPU, \method{} generates a stereo video, including the left view, in 446.1\,s, compared with 984.5\,s for DissolveStereo$^\dagger$ and 825.4\,s for StereoWorld.
Beyond the left view, our right view adds 234.8\,s, about as much as generating the left view itself.
These gains follow directly from the design of our method: the right view needs a single sampling pass after the branch, while DissolveStereo$^\dagger$ repeats parts of the trajectory several times, and our method uses 2.4$\times$ fewer FLOPs.
Moreover, because each refresh needs only the current left state, the two views can run on separate GPUs.
Video-to-stereo also uses fewer FLOPs than the baselines (\mbox{Appendix~\Cref{tab:flops_breakdown_v2s}}). \Cref{sec:supp_flops} explains the FLOP counts for both tasks.

\vspace{-3pt}
\subsection{Qualitative Evaluation}
\label{sec:qual}
\begin{figure*}[tp]
\centering
\includegraphics[width=\textwidth]{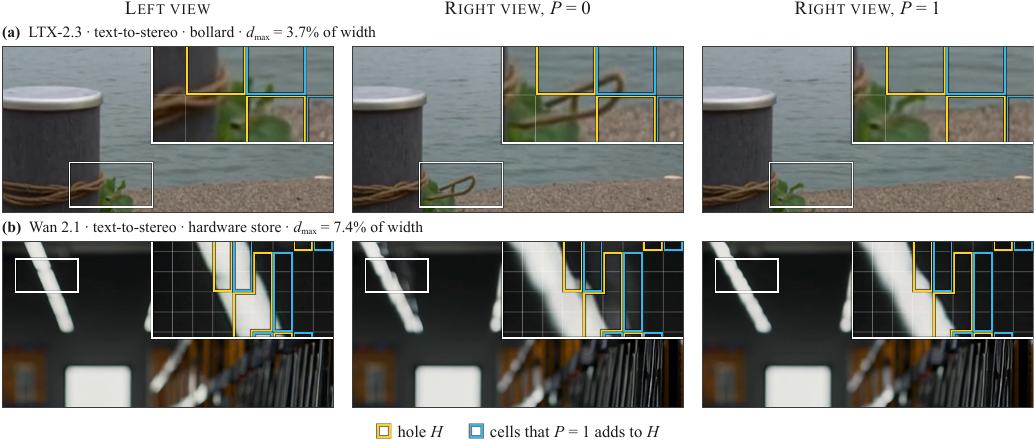}
\caption{\textbf{Boundary padding at refreshes.} Each row shows the same crop in the left view and two right views, with the seed, schedule, and $d_{\max}$ held fixed. Insets enlarge the white boxes. Yellow outlines the hole $H$ at the last refresh. Blue outlines the cells that $P=1$ adds to $H$. (a) The bollard shifts one cell and the water stays in place, leaving a one-cell hole. Padding lets the donor repaint the adjacent cells, so the rope ends at the bollard. (b) On Wan~2.1, padding removes a doubled edge along the light tube. Rows (a) and (b) use prompts 19 and 15 in \mbox{Appendix~\Cref{tab:supp_prompts20}}.}
\label{fig:padding}
\end{figure*}

\Cref{fig:qual_t2s,fig:qual_v2s} compare right views at 20, 24, and 30\% disparity, with close-ups at 30\%.
In text-to-stereo, the piano and carousel examples show how disocclusions affect the result.
The DissolveStereo variants can leave faint copies of foreground objects, SVG can smear silhouettes, and StereoCrafter can leave black regions.
\method{} fills the newly exposed background more cleanly.
In video-to-stereo, the close-ups show differences around the roadside shed and excavator bucket.
Several baselines distort the shed or leave gaps near the bucket, while \method{} better preserves the scene around these boundaries.
Additional Wan~2.1 examples appear in \mbox{Appendix~\Cref{fig:supp_qual_t2s_potter}} (text-to-stereo) and \mbox{Appendix~\Cref{fig:supp_qual_v2s}} (video-to-stereo). \mbox{Appendix~\Cref{fig:supp_qual_ltx}} shows both tasks on LTX-2.3.

\vspace{-3pt}
\subsection{Ablation Study}
\label{sec:ablations}
\begin{table}[t]
\centering
\footnotesize
\setlength{\tabcolsep}{1.8pt}
\renewcommand{\arraystretch}{0.94}
\caption{\textbf{Depth source ablation on Wan~2.1.} \method{} re-estimates depth with DA3; \emph{Dissolved} is DissolveStereo's single-step DepthCrafter~\cite{hu2024-DepthCrafter} depth of the finished left video.}
\label{tab:t2s_depth}
\vspace{-0.2cm}
\begin{tabular*}{\columnwidth}{@{\extracolsep{\fill}}lcccccc}
\toprule
Depth & iSQoE$\downarrow$ & MEt3R$\downarrow$ & CLIP-F$\uparrow$ & IQ$\uparrow$ & TF$\uparrow$ & AQ$\uparrow$ \\
\midrule
\method{} & \rone{0.6674} & \rone{8.295} & \rone{97.44} & 0.664 & 0.994 & \rone{0.553} \\
Dissolved & 0.6684 & 8.948 & 97.13 & \rone{0.671} & \rone{0.995} & 0.552 \\
\bottomrule
\end{tabular*}
\vspace{-0.5cm}
\end{table}

\paragraph{Depth source.}
\Cref{tab:t2s_depth} compares our depth estimates against DissolveStereo's \emph{dissolved depth} on 50 Wan~2.1 text-to-stereo prompts at 16\% disparity with $P=1$.
DissolveStereo estimates one coarse depth map from the finished left video with a single DepthCrafter~\cite{hu2024-DepthCrafter} step.

\paragraph{Boundary padding.}
\Cref{fig:padding} compares $P=0$ and $P=1$ with the left video and warp schedule fixed.
Without padding, a loop of rope extends into the water beside the bollard on LTX-2.3, and a light tube appears doubled on Wan~2.1.
Expanding the hole by one latent cell lets the donor repaint these edges and remove the artifacts.
\mbox{Appendix~\Cref{fig:supp_padding}} shows three more examples, and \cref{sec:supp_padding} reports the MEt3R trade-off at lower disparity.

\FloatBarrier

\section{Conclusion}
We presented \method{}, a training-free approach that extends frozen
text-to-video models to stereoscopic video generation. Our central
observation is that depth estimated from intermediate predictions
stabilizes early enough to guide stereo branching, leaving most of
the sampling trajectory available to complete newly visible regions.
The donor chain refreshes shared content from the left view while
preserving the right view's evolving disocclusions, allowing both
views to develop together. The same mechanism supports
video-to-stereo conversion and provides direct
control over stereo separation. Experiments on Wan~2.1 and LTX-2.3
demonstrate improvements in stereo quality across evaluated
settings.
Together, these results show that pretrained video generators can
support controllable stereo synthesis without stereo-specific
training or architectural changes.

\vspace{-10pt}
\paragraph{Limitations and future work.}
Because \method{} relies on estimated depth to align shared surfaces
and to decide which regions must be generated, its quality is bounded
by the accuracy of that depth; errors near occlusion boundaries can
copy foreground content into background, producing ghosting.
Moreover, because the warp operates in the spatially compressed latent
space of the diffusion backbone, shifts are quantized to whole latent
cells (8 pixels on Wan~2.1 and 32 on LTX-2.3), so nearby surfaces may
receive the same shift and small disparities may round to zero,
limiting fine control over stereo separation on coarser latent grids.
Pixel-space or sub-cell warping at finer resolution are natural directions for addressing this issue.
Finally, since the donor chain is not specific to two
views, it may extend to generating more than two views.

\section*{Acknowledgments}
This work was supported in part by the Israel Science Foundation (grant 2203/24) and by the Empire AI Postdoctoral Fellowship.

{\small
\bibliographystyle{ieeenat_fullname}
\bibliography{references}
}

\clearpage
\appendix
\crefalias{section}{appendix}
\crefalias{subsection}{appendix}
\setcounter{equation}{0}
\renewcommand{\theequation}{S\arabic{equation}}
\renewcommand{\theHequation}{supp.\arabic{equation}}

\ifdefined\StereoGraftMainDocument
\section*{Appendix Contents}
\begingroup
\small\setlength{\parindent}{0pt}
\hyperref[sec:supp_results]{\ref*{sec:supp_results}. Quantitative Evaluation Details}\dotfill\pageref*{sec:supp_results}\par
\hyperref[sec:supp_qual]{\ref*{sec:supp_qual}. Qualitative Evaluations and Comparisons}\dotfill\pageref*{sec:supp_qual}\par
\hyperref[sec:supp_ablations]{\ref*{sec:supp_ablations}. Ablations}\dotfill\pageref*{sec:supp_ablations}\par
\hyperref[sec:supp_v2s]{\ref*{sec:supp_v2s}. Video-to-Stereo Details}\dotfill\pageref*{sec:supp_v2s}\par
\hyperref[sec:supp_details]{\ref*{sec:supp_details}. Implementation Details}\dotfill\pageref*{sec:supp_details}\par
\hyperref[sec:supp_prompts]{\ref*{sec:supp_prompts}. Prompt List}\dotfill\pageref*{sec:supp_prompts}\par
\endgroup
\fi

\section{Quantitative Evaluation Details}
\label{sec:supp_results}

We use the notation of the main paper. The prefix S identifies appendix equations.

\subsection{StereoWorld Inputs and Seeds}
\label{sec:supp_stereoworld}

We give StereoWorld the benchmark prompt or input clip caption (\cref{tab:supp_config}) in place of a caption from its VideoLLaMA3 captioner. Its second pass generates fresh noise from a seed. At $832\times480$, seed 0 reproduces the initial noise used for our left videos. In an earlier run, it also reproduced almost the same view. For text-to-stereo, we therefore average results from seeds 1 and 7. For conversion, the left view is a real clip, so we use seed 0.

\subsection{FLOP Counts}
\label{sec:supp_flops}
\begin{table}[t]
\centering
\footnotesize
\setlength{\tabcolsep}{3pt}
\renewcommand{\arraystretch}{0.94}
\caption{\textbf{Cost of generating one stereo video on Wan~2.1.} Each video has 81 frames at $832\times480$ and takes 50 sampling steps. Each entry gives the number of calls times the cost per call. A guided step uses one conditional and one unconditional DiT call. A batch of two contains both views. The two-GPU row gives the cost on each GPU. Totals use unrounded values.}
\label{tab:flops_breakdown}
\begin{tabular*}{\columnwidth}{@{\extracolsep{\fill}}lrrr}
\toprule
Network call & Calls & TFLOPs/call & PFLOPs \\
\midrule
\multicolumn{4}{@{}l}{\emph{Shared left view (all methods)}} \\
umT5 text encoder & 2 & 4.8 & 0.01 \\
DiT, 21 latent frames & 100 & 283.0 & 28.30 \\
VAE decoder & 1 & 275.4 & 0.28 \\
Left view & & & 28.59 \\
\midrule
\multicolumn{4}{@{}l}{\emph{Stereo stage of} \method{}} \\
VAE decoder ($\widehat L$) & 4 & 275.4 & 1.10 \\
Depth Anything~3 & 4 & 133.6 & 0.53 \\
DiT, right branch & 88 & 283.0 & 24.90 \\
VAE decoder & 1 & 275.4 & 0.28 \\
Stereo stage\,/\,total & & & 26.82\,/\,55.40 \\
Two GPUs: GPU 1\,/\,GPU 2 & & & 28.59\,/\,26.82 \\
\midrule
\multicolumn{4}{@{}l}{\emph{Stereo stage of} DissolveStereo$^\dagger$} \\
DepthCrafter CLIP encoder & 1 & 27.1 & 0.03 \\
DepthCrafter VAE encoder & 1 & 149.8 & 0.15 \\
DepthCrafter U-Net & 11 & 177.2 & 1.95 \\
DepthCrafter VAE decoder & 1 & 403.3 & 0.40 \\
DiT, batch of two & 106 & 566.0 & 60.00 \\
DiT, right view alone & 138 & 283.0 & 39.05 \\
VAE decoder & 1 & 275.4 & 0.28 \\
Stereo stage\,/\,total & & & 101.86\,/\,130.44 \\
\midrule
\multicolumn{4}{@{}l}{\emph{Stereo stage of} StereoWorld~\cite{xing2026stereoworld}} \\
umT5 text encoder & 2 & 4.8 & 0.01 \\
VAE encoder, 81 frames (tiled) & 1 & 366.3 & 0.37 \\
DiT, 42 latent frames & 100 & 961.5 & 96.15 \\
VAE decoder (tiled) & 2 & 617.4 & 1.23 \\
VAE encoder, 9 frames (tiled) & 1 & 42.0 & 0.04 \\
Stereo stage\,/\,total & & & 97.80\,/\,126.39 \\
\bottomrule
\end{tabular*}
\end{table}

\begin{table}[t]
\centering
\footnotesize
\setlength{\tabcolsep}{3pt}
\renewcommand{\arraystretch}{0.94}
\caption{\textbf{Cost of converting one video on Wan~2.1.} Each input has 81 frames at $512\times512$. We use a 100-step schedule and count FLOPs as in \cref{tab:flops_breakdown}. Each inversion step uses two unguided fixed-point iterations of one DiT call each. The left-view entries include encoding and inversion. StereoWorld processes two overlapping spatial tiles per DiT evaluation. Totals use unrounded values.}
\label{tab:flops_breakdown_v2s}
\begin{tabular*}{\columnwidth}{@{\extracolsep{\fill}}lrrr}
\toprule
Network call & Calls & TFLOPs/call & PFLOPs \\
\midrule
\multicolumn{4}{@{}l}{\emph{\method{}}} \\
VAE encoder (input) & 1 & 107.2 & 0.11 \\
DiT, inversion & 140 & 141.2 & 19.77 \\
Left view & & & 19.88 \\
Depth Anything~3 & 1 & 294.4 & 0.29 \\
DiT, right branch & 138 & 141.2 & 19.49 \\
VAE decoder & 1 & 180.5 & 0.18 \\
Stereo stage\,/\,total & & & 19.96\,/\,39.84 \\
\midrule
\multicolumn{4}{@{}l}{\emph{DissolveStereo$^\dagger$}} \\
VAE encoder (input) & 1 & 107.2 & 0.11 \\
DiT, inversion & 200 & 141.2 & 28.24 \\
Left view & & & 28.35 \\
DepthCrafter CLIP encoder & 1 & 27.1 & 0.03 \\
DepthCrafter VAE encoder & 1 & 90.4 & 0.09 \\
DepthCrafter U-Net & 11 & 102.8 & 1.13 \\
DepthCrafter VAE decoder & 1 & 246.5 & 0.25 \\
DiT, batch of two & 122 & 282.4 & 34.45 \\
DiT, right view alone & 222 & 141.2 & 31.35 \\
VAE decoder & 1 & 180.5 & 0.18 \\
Stereo stage\,/\,total & & & 67.48\,/\,95.82 \\
\midrule
\multicolumn{4}{@{}l}{\emph{StereoWorld~\cite{xing2026stereoworld}}} \\
umT5 text encoder & 2 & 4.8 & 0.01 \\
VAE encoder, 81 frames (tiled) & 1 & 255.9 & 0.26 \\
DiT, 42 latent frames (tiled) & 200 & 404.5 & 80.89 \\
VAE decoder (tiled) & 2 & 431.3 & 0.86 \\
VAE encoder, 9 frames (tiled) & 1 & 29.4 & 0.03 \\
Total & & & 82.05 \\
\bottomrule
\end{tabular*}
\end{table}

\Cref{tab:flops_breakdown,tab:flops_breakdown_v2s} give the cost of generating or converting one stereo video on Wan~2.1. The text-to-stereo totals correspond to the PFLOPs in the main paper.

\paragraph{Counting.}
We profiled one prompt and one clip with PyTorch's \texttt{FlopCounterMode}. It counts matrix products, convolutions, and attention, with two operations per multiply-add. It excludes elementwise operations, normalization, and softmax. For each input shape, we multiply the FLOPs per network call by the number of calls per video. We exclude model loading. Warping, disparity computation, and sampler updates contribute no FLOPs under this convention. DiT calls account for 96.0\% of the text-to-stereo total for \method{}, 98.5\% for StereoWorld, and 97.6\% for DissolveStereo$^\dagger$. In conversion, the corresponding shares are 98.5, 98.6, and 98.1\%.

\paragraph{Cost of one DiT call.}
All methods use the 1.3B-parameter Wan~2.1 DiT~\cite{wan2025wan}, with width $d=1536$, feed-forward width $d_{\mathrm{ff}}=8960$, and $B=30$ blocks. For $n$ video tokens of $k=64$ latent values each and $m=512$ text tokens of width $d_{\mathrm t}=4096$, a call on one sample costs
\[
\begin{aligned}
&2\big[B(6nd^2+2n^2d+2nmd+2md^2+2nd\,d_{\mathrm{ff}})\\
&\quad+2ndk+m(d_{\mathrm t}d+d^2)+256d+7d^2\big]
\end{aligned}
\]
FLOPs. In each block, $6nd^2$ counts video-token projections and $2md^2$ counts text-key and text-value projections. The attention products contribute $2n^2d$ for self-attention and $2nmd$ for cross-attention. The feed-forward network adds $2nd\,d_{\mathrm{ff}}$. Outside the blocks, we count the patch embedding, output projection, and text and timestep embeddings.

At $832\times480$, an 81-frame video has 21 latent frames and $n=32{,}760$ tokens. One call costs 283.0 TFLOPs, of which 69.9\% comes from self-attention products. At $512\times512$, the token count falls to $n=21{,}504$, the cost to 141.2 TFLOPs, and the self-attention share to 60.4\%.

The umT5 encoder has $L=24$ layers of width $d_{\mathrm u}=4096$ and a gated feed-forward network of width $f=10240$. For $m=512$ tokens, its cost is $2L\,[m(4d_{\mathrm u}^2+3d_{\mathrm u}f)+2m^2d_{\mathrm u}]$ FLOPs, or 4.8 TFLOPs. The profiler matched these expressions exactly for umT5 and for every DiT call we used, including batches of one or two 21-frame latents, 42-frame latents, and StereoWorld's conversion tiles. For the autoencoders and depth models, we use the profiler counts directly.

\paragraph{\method{}.}
In text-to-stereo, we first warp after step 5. The right branch then makes one guided evaluation at each of the remaining 44 steps. A refresh uses that step's right-view prediction to fill the holes. On two GPUs, one GPU runs the text encoder and generates the left view, and the other runs the stereo stage. The total FLOPs stay the same. In conversion, all warps read saved left latents from inversion and require no extra DiT calls.

\paragraph{DissolveStereo$^\dagger$.}
DepthCrafter processes the completed $832\times512$ left video. Five guided denoising steps and one final clean-depth prediction at an intermediate timestep use 11 U-Net calls in total.

The stereo stage starts with seven passes over the first eight steps. The first pass evaluates all eight. Each later pass evaluates only the six steps that rebuild the right view from the warped left latent. Throughout these passes and the next two steps, the right view uses the left view's attention queries, so each DiT call processes both latents together. The second of those two steps runs eight times. Altogether, this gives 53 guided evaluations, or 106 calls on batches of two.

The final 40 steps process only the right latent. Six steps run 8, 3, 6, 6, 6, and 6 times, respectively. The rest run once, giving 69 guided evaluations, or 138 calls. Processing the left latent for the shared queries costs 30.00 PFLOPs. A call on two latents costs exactly twice a call on one, so substituting the queries adds no counted FLOPs. Our adaptation skips updates that the next rebuild would overwrite and skips the left latent whenever the views do not share queries. This reduces the stereo stage from 536 to 350 single-sample DiT passes.

For conversion, the sampler starts at the inverted noise, so DissolveStereo$^\dagger$ first inverts all 100 steps (200 DiT calls). The stereo stage again starts with seven passes, now over the first 15 steps. The first pass evaluates all 15. The other six evaluate only the six rebuild steps. The views share queries for three more steps, the last of which runs eight times. This gives 61 guided evaluations, or 122 calls on batches of two. Of the remaining 82 right-view steps, six run 8, 3, 6, 6, 6, and 6 times and the rest run once. This gives 111 guided evaluations, or 222 calls. Skipping unused evaluations reduces the stereo stage from 904 to 466 single-sample DiT passes.

\input{figures/fig_supp_qual_v2s}
\input{figures/fig_qual_t2s_potter}
\input{figures/fig_qual_t2s_more}
\input{figures/fig_qual_ltx}

\paragraph{StereoWorld.}
StereoWorld uses its own umT5 and VAE to convert the completed left video. Its stereo LoRA is merged into the Wan~2.1 1.3B DiT. Each of the 100 DiT calls (50 guided steps) processes 21 right-view latent frames followed by 21 left-view latent frames. This doubles the token count to $65{,}520$. Since self-attention products grow with $n^2$, each call costs 961.5 TFLOPs, or 3.40 times the cost for 21 frames. Self-attention products account for 82.3\% of that cost.

The VAE decodes nine overlapping spatial tiles at a cost of 617.4 TFLOPs per decode, up from 275.4 without tiling. The released long-video code decodes each segment, re-encodes its last nine frames for the next segment, then decodes again for output. For a single 81-frame segment, the first decode and the re-encoding use 0.66 PFLOPs without contributing to the output.

StereoWorld uses the same conversion procedure for real clips. Its code splits the DiT input into overlapping tiles of at most $60\times108$ latent cells unless the input is exactly 60 cells high or 108 cells wide. The text-to-stereo latent is 60 cells high, so it needs no tiling. At the $512\times512$ conversion resolution, the $64\times64$ latent splits into two $60\times64$ tiles. Each guided step takes four calls, each with 42 latent frames and $n=40{,}320$ tokens. At 404.5 TFLOPs per call, the 200 calls cost 80.89 PFLOPs. Processing the same clips without tiling would cost 45.27 PFLOPs for 100 calls.

\section{Qualitative Evaluations and Comparisons}
\label{sec:supp_qual}

We show examples at 20, 24, and 30\% disparity, with a close-up at 30\%. The project page provides videos for these comparisons and the ablations.

\paragraph{Video-to-stereo.}
\Cref{fig:supp_qual_v2s} adds three Stereo4D test clips converted on Wan~2.1. All methods except the original DissolveStereo use the input clip as the left view.

\paragraph{Text-to-stereo.}
\Cref{fig:supp_qual_t2s_potter} and its continuation add five Wan~2.1 text-to-stereo examples, including the potter's wheel, in the same layout as \cref{fig:qual_t2s}.

\paragraph{LTX-2.3.}
\Cref{fig:supp_qual_ltx} shows two prompts and three Stereo4D clips from the LTX-2.3 comparison in \cref{tab:ltx_dissolve}. For each example, \method{} and DissolveStereo$^\dagger$ start with the same left view. The panels show the right view each method produces.

\section{Ablations}
\label{sec:supp_ablations}

\subsection{Branch and Refresh Schedule}
\label{sec:supp_branch}
\begin{table}[tbp]
\centering
\footnotesize
\setlength{\tabcolsep}{1.8pt}
\renewcommand{\arraystretch}{0.94}
\caption{\textbf{Warp schedules on Wan~2.1.} We use the same 50 prompts and left videos for each schedule, estimate depth at every warp, and set $P=1$ and $d_{\max}$ to 16\% of frame width. Each row gives the branch step $r_0$ followed by its refresh steps, counting from noise to video over 50 steps. The groups vary the first warp, last refresh, and refresh count, respectively. An asterisk marks the default. Ellipses indicate steps five apart, except in the last row, which refreshes at every step. Scores are means. \Cref{fig:branch} shows median per-prompt differences. MEt3R and CLIP-F are scaled by 100. \rankkey{}}
\label{tab:t2s_branch}
\begin{tabular*}{\columnwidth}{@{\extracolsep{\fill}}lcccccc}
\toprule
Warp steps & iSQoE$\downarrow$ & MEt3R$\downarrow$ & CLIP-F$\uparrow$ & IQ$\uparrow$ & TF$\uparrow$ & AQ$\uparrow$ \\
\midrule
\multicolumn{7}{@{}l}{\textit{When to branch ($r_0$; last refresh $r_m{=}20$)}} \\
2$\to$5$\to$10$\to$15$\to$20 & \rone{0.6662} & 8.561 & 97.32 & \rone{0.665} & 0.994 & \rone{0.553} \\
5$\to$10$\to$15$\to$20$^\ast$ & 0.6674 & 8.295 & \rone{97.44} & \rtwo{0.664} & 0.994 & \rone{0.553} \\
10$\to$15$\to$20 & \rtwo{0.6663} & 8.273 & 97.38 & 0.663 & 0.994 & 0.550 \\
15$\to$20 & 0.6666 & 8.367 & \rtwo{97.41} & \rtwo{0.664} & 0.994 & 0.551 \\
19$\to$20 & 0.6674 & \rtwo{8.216} & 97.39 & \rtwo{0.664} & 0.994 & 0.551 \\
20 (no donor) & 0.6675 & \rone{7.995} & \rtwo{97.41} & 0.660 & 0.994 & 0.550 \\
\midrule
\multicolumn{7}{@{}l}{\textit{When to stop refreshing ($r_m$; $r_0{=}5$)}} \\
5 (no refresh) & 0.6736 & 14.896 & 96.24 & \rone{0.673} & 0.994 & 0.552 \\
5$\to$10 & \rtwo{0.6686} & 11.169 & 96.91 & \rtwo{0.671} & 0.994 & \rtwo{0.556} \\
5$\to$10$\to$15 & \rtwo{0.6686} & 9.299 & 97.14 & 0.667 & 0.994 & \rone{0.559} \\
5$\to\cdots\to$20$^\ast$ & \rone{0.6674} & 8.295 & \rtwo{97.44} & 0.664 & 0.994 & 0.553 \\
5$\to\cdots\to$30 & 0.6741 & \rtwo{7.620} & \rtwo{97.44} & 0.661 & 0.994 & 0.543 \\
5$\to\cdots\to$40 & 0.6790 & \rone{7.198} & \rone{97.54} & 0.662 & 0.994 & 0.539 \\
\midrule
\multicolumn{7}{@{}l}{\textit{Refreshes between 5 and 20}} \\
5$\to$20 & 0.6708 & 8.741 & 97.35 & \rtwo{0.665} & 0.994 & \rtwo{0.554} \\
5$\to$10$\to$15$\to$20$^\ast$ & \rtwo{0.6674} & \rtwo{8.295} & \rtwo{97.44} & 0.664 & 0.994 & 0.553 \\
5$\to$6$\to\cdots\to$20 & \rone{0.6639} & \rone{8.148} & \rone{97.45} & \rone{0.667} & 0.994 & \rone{0.556} \\
\bottomrule
\end{tabular*}
\end{table}

\input{figures/fig_branch}
\begin{figure*}[tp]
\centering
\includegraphics[width=\textwidth]{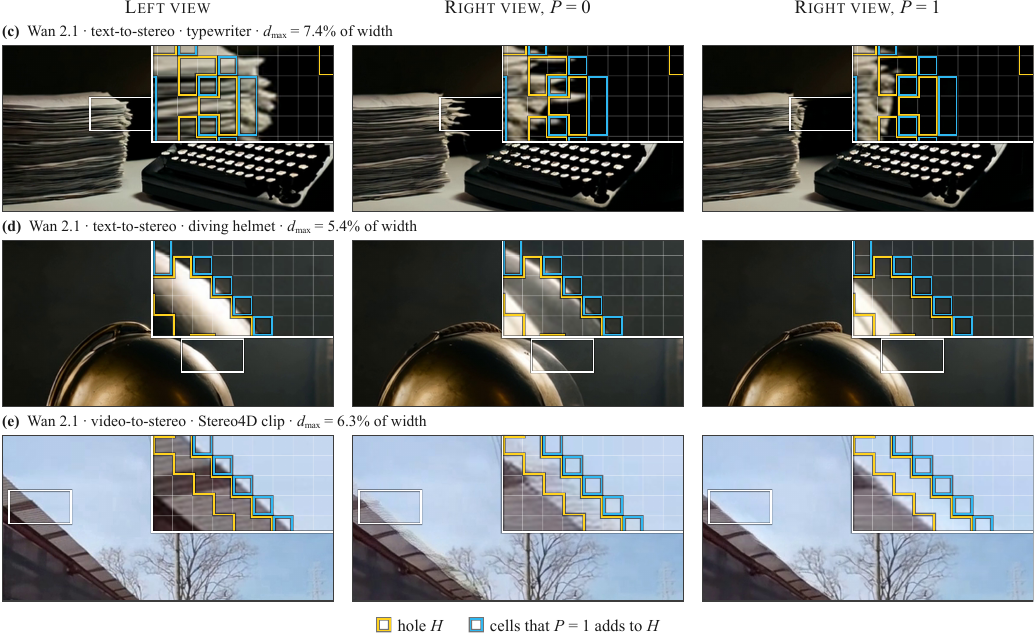}
\caption{\textbf{Additional boundary padding examples on Wan~2.1.} The crops, insets, and cell outlines follow \cref{fig:padding}. Padding by one cell removes paper extending beyond the stack (c), a second helmet outline (d), and a repeated roof edge against the sky (e). Row (c) uses prompt 5 in \cref{tab:supp_prompts20}. Row (e) uses a Stereo4D clip outside the 50-clip test set.}
\label{fig:supp_padding}
\end{figure*}

We varied the warp schedule on Wan~2.1 while keeping the prompts and left videos fixed. \Cref{tab:t2s_branch} reports mean scores. \Cref{fig:branch} shows how individual prompts and image details respond to the schedule.

\paragraph{First branch.}
When the last refresh is at step 20, moving the first branch from step 2 to step 19 changes MEt3R by at most 0.35. A single warp at step 20 gives the lowest mean MEt3R in this group (7.995). Yet beside the pot in \cref{fig:branch}, the newly exposed background contains a faint duplicate and a white smear.

\paragraph{Last refresh.}
When we branch at step 5, MEt3R falls from 14.896 with no refreshes to 8.295 with refreshes through step 20 and 7.198 through step 40. Beyond step 20, two other scores worsen. At steps 20, 30, and 40, iSQoE rises from 0.6674 to 0.6741 to 0.6790, and AQ falls from 0.553 to 0.543 to 0.539.

\paragraph{Refresh frequency.}
By default, we branch at step 5 and refresh at steps 10, 15, and 20 ($m=3$). Refreshing at every step from 5 through 20 improves every reported score except TF, which stays the same. It also requires 12 more decodings of $\widehat L$ and 12 more depth estimates. From the run logs, depth estimation alone takes about 146\,s longer per video. Extending the refresh schedule or refreshing more often adds only decoding and depth-estimation work (\cref{sec:supp_flops}). Branching earlier adds DiT calls because the right view needs a guided evaluation at every step after $r_0$.

\subsection{Boundary Padding}
\label{sec:supp_padding}

In three additional Wan~2.1 examples (\cref{fig:supp_padding}), padding removes an extra paper edge, a doubled helmet outline, and a repeated roof edge. The average MEt3R score favors the unpadded version. With the default schedule in \cref{tab:t2s_branch} and a smaller disparity of 8\%, MEt3R is 0.21 lower at $P=0$ than at $P=1$ (95\% interval 0.12 to 0.31).

\section{Video-to-Stereo Details}
\label{sec:supp_v2s}
\label{sec:supp_inversion}

We keep the input video $V$ as the left view. To generate the right view, we encode $V$ and run the Euler sampler backward from $E(V)$ toward noise. Each reverse step uses two fixed-point iterations on Wan~2.1 and three on LTX-2.3~\cite{pan2023effective}. We only invert as far as the first warp and save the states needed for later warps. We estimate depth once, from $V$, and use it to warp the saved states when we create or refresh the right view. \Cref{tab:supp_v2s_procedure} gives the algorithm. \Cref{tab:supp_inversion} lists the settings for each backbone.

\paragraph{Step numbering.}
The noise levels in the main paper run from $t_N=1$ to $t_0=0$, with state $x_k$ at $t_k$. We count sampling steps from 0 to $N-1$, so step $j$ takes $x_{N-j}$ to $x_{N-j-1}$. In a schedule $r_0\to r_1\to\cdots\to r_m$, the first warp creates the right view and the remaining $m$ warps refresh it. We warp at the end of step $r$ and fill holes at that step's final noise level, $t_{N-r-1}$. On a refresh step, this warp replaces the right view's Euler update.

\paragraph{Reverse Euler update.}
To reverse an Euler step, we start with $x_{k-1}$ and recover the noisier state $x_k$. The forward update gives
\begin{equation}
x_k=x_{k-1}+(t_k-t_{k-1})\,v_\theta(x_k,t_k),
\label{eq:supp_inv_implicit}
\end{equation}
where the velocity itself depends on $x_k$. We approximate the solution by fixed-point iteration~\cite{pan2023effective}, starting from
\begin{equation}
z^{(0)}=\begin{cases}(1-t_1)\,E(V)+t_1\xi, & k=1,\\[2pt] x_{k-1}, & k>1,\end{cases}
\label{eq:supp_inv_init}
\end{equation}
and repeating
\begin{equation}
z^{(i+1)}=x_{k-1}+(t_k-t_{k-1})\,v_\theta\big(z^{(i)},t_k\big)
\label{eq:supp_inv_update}
\end{equation}
for $i=0,\dots,J-1$. We then set $x_k=z^{(J)}$. The clean latent is $x_0=E(V)$, and $\xi$ is a standard Gaussian sample drawn with a fixed seed. For the first reverse step, we initialize on the interpolation path at $t_1$. For later steps, we start from the previous state. On LTX-2.3, we compute the velocity from the predicted clean latent as $v_\theta(z,t)=(z-\hat x_0)/t$. We store the inversion state in 32-bit floating point and run the network in bfloat16.

\begin{table}[t]
\centering
\small
\caption{\textbf{Converting one video to stereo.} We count sampling steps $j$ from zero. The first warp at $r_0$ creates the right view. Warps at $r_1<\dots<r_m$ refresh it (\cref{sec:supp_v2s}).}
\label{tab:supp_v2s_procedure}
\fbox{\begin{minipage}{\dimexpr\columnwidth-2\fboxsep-2\fboxrule\relax}
\footnotesize
\textbf{Input:} video $V$, schedule $t_N>\dots>t_0$, warp steps $r_0,\dots,r_m$, iterations $J$, padding $P$.
\begin{enumerate}[leftmargin=*,nosep,label=\arabic*.]
\item \emph{Encode.} $x_0\leftarrow E(V)$.
\item \emph{Invert.} For $k=1,\dots,N-r_0$, solve \cref{eq:supp_inv_implicit} for $x_k$ with $J$ fixed-point updates (\cref{eq:supp_inv_init,eq:supp_inv_update}). Keep $x_{N-r-1}$ for $r\in\{r_0,\dots,r_m\}$.
\item \emph{Depth.} Estimate depth once from $V$. Use it to compute the shift $\mathcal S$ and the holes $H$. Both stay fixed. Extend $H$ by $P$ cells to the right to obtain $H^{+}$.
\item \emph{First warp.} Set $R\leftarrow\mathcal S[x_{N-r_0-1}]$ outside $H$. Inside $H$, set $R\leftarrow(1-t)\,b+t\epsilon$, where $t=t_{N-r_0-1}$ and $\epsilon$ is fresh Gaussian noise. Compute the background guess $b$ as in the main paper, using $E(V)$ in place of $\widehat L$.
\item \emph{Right-view sampling.} At each step $j=r_0+1,\dots,N-1$, evaluate the network on $R$ to obtain $\widehat R$.
  \begin{itemize}[leftmargin=*,nosep]
  \item At a refresh ($j=r_i$ for some $i\ge1$), set $R\leftarrow\mathcal S[x_{N-j-1}]$ outside $H^{+}$. Inside $H^{+}$, set $R\leftarrow(1-t)\,\widehat R+t\epsilon$ with $t=t_{N-j-1}$ and fresh noise $\epsilon$.
  \item At all other steps, take the Euler step to $t_{N-j-1}$.
  \end{itemize}
\item \emph{Output.} Return $V$ as the left view and $D(R)$ as the right view.
\end{enumerate}
\end{minipage}}
\end{table}

\begin{table}[t]
\centering
\footnotesize
\setlength{\tabcolsep}{3pt}
\renewcommand{\arraystretch}{1.05}
\caption{\textbf{Inversion and sampling settings.} Both backbones warp at steps $30\to40\to50\to60\to70\to80$ of a 100-step schedule. Each warp uses the noise level $t$ at the end of its step. The step numbers match across backbones, but the noise levels differ. Each network call is one video-transformer evaluation.}
\label{tab:supp_inversion}
\begin{tabular}{@{}>{\raggedright\arraybackslash}p{0.27\columnwidth}>{\raggedright\arraybackslash}p{0.33\columnwidth}>{\raggedright\arraybackslash}p{0.33\columnwidth}@{}}
\toprule
 & Wan~2.1 & LTX-2.3 \\
\midrule
Text prompt & Empty & Caption of the input clip \\
Reverse steps $\times$ iterations $J$ & $70\times2$ & $70\times3$ \\
Inversion guidance & None & None \\
Inversion network calls & 140 & 210 \\
Right-view guidance & CFG, scale 5, Wan~2.1 default negative prompt & None \\
Right-view steps (network calls) & 69 (138) & 69 (69) \\
Sampler & Euler & Euler \\
$t$ at first warp (step 30) & 0.870 & 0.947 \\
$t$ at refreshes (steps 40--80) & 0.812, 0.743, 0.658, 0.551, 0.414 & 0.920, 0.885, 0.837, 0.767, 0.656 \\
\bottomrule
\end{tabular}
\end{table}

\ifdefined\StereoGraftMainDocument\else
\addtocontents{toc}{\protect\columnbreak}
\fi
\section{Implementation Details}
\label{sec:supp_details}

\subsection{Evaluation Protocol}
\label{sec:supp_protocol}

\paragraph{Benchmarks.}
For each method and disparity setting, we generate one video per prompt, for a total of 100 videos. \Cref{tab:supp_prompts20} gives 20 example prompts. \method{} and DissolveStereo$^\dagger$ use the seed from the left video. For conversion, we randomly selected 50 Stereo4D test clips using fixed seeds~\cite{jin2025stereo4d}. We prepared each input once for all methods, taking frames 0--80 at the native $512\times512$ resolution and 30 frames per second.

\paragraph{Disparity settings.}
Our disparity setting $k$ follows the original DissolveStereo, which computes pixel shifts by multiplying its depth map by $k\%$ of the frame width. \Cref{tab:supp_config} gives the corresponding parameters for the other methods. For SVG, we set the maximum camera baseline to $0.72\,k/100$\,m at a width of 576 pixels and $0.64\,k/100$\,m at 512 pixels for conversion. With SVG's 800-pixel focal length and inverse depth normalized to $[0.1, 1.1]$\,m$^{-1}$, the nearest and farthest surfaces then differ in shift by $k\%$ of the frame width. \method{} and DissolveStereo$^\dagger$ share the same maximum disparity $d_{\max}$ at each setting. We compare StereoWorld separately because it has no disparity control (\cref{sec:supp_stereoworld}).

\subsection{Baseline Configurations}
\label{sec:supp_baselines}

\Cref{tab:supp_config} gives the settings for the comparisons in the main paper. Unless noted, each row uses the same configuration across prompts, clips, and disparity settings. Apart from DissolveStereo$^\dagger$, we use each baseline's released generator. For example, SVG uses Zeroscope and the original DissolveStereo uses DynamiCrafter. Scores for these pipelines reflect both the generator and the stereo method.

\begin{table*}[t]
\centering
\scriptsize
\setlength{\tabcolsep}{2.5pt}
\renewcommand{\arraystretch}{1.12}
\caption{\textbf{Settings used in each comparison.} T2S denotes text-to-stereo and V2S video-to-stereo. Output sizes give width, height, and frame count, followed by the stored frame rate. Wan~2.1 conversion keeps all 81 input frames but saves them at its default 16\,fps. The source clips are 30\,fps. Sampling steps start at 0. \Cref{sec:supp_protocol} defines the disparity setting $k$. For DissolveStereo$^\dagger$, settings omitted here and in \cref{tab:supp_ds_port} match \method{} on the same backbone and task.}
\label{tab:supp_config}
\begin{tabular}{@{}>{\raggedright\arraybackslash}p{1.75cm}>{\raggedright\arraybackslash}p{1.85cm}>{\raggedright\arraybackslash}p{3.0cm}>{\raggedright\arraybackslash}p{3.2cm}>{\raggedright\arraybackslash}p{1.45cm}>{\raggedright\arraybackslash}p{5.0cm}@{}}
\toprule
Method, task & Output & Sampler and steps & Guidance; prompt; negative prompt & Precision; seed & Depth and disparity \\
\midrule
\method{}, Wan~2.1, T2S & $832\times480\times81$, 16\,fps & UniPC (order 2, flow shift 3), 50 steps; one first-order step after each warp & CFG 5; benchmark prompt; Wan~2.1 default negative prompt & bf16, VAE fp32; seed of the left video & DA3-Large on the decoded $\widehat L$ at each of the 4 warps $5\to10\to15\to20$; 8-pixel cells; $P=1$ \\
\method{}, Wan~2.1, V2S & $512\times512\times81$, 16\,fps & Euler (UniPC at first order, corrector off), 100 steps; inversion of 70 steps, 2 iterations each & Right view CFG 5, inversion unguided; empty prompt; Wan~2.1 default negative prompt & bf16, VAE fp32; 0 & DA3-Large once on the input; warps $30\to40\to\cdots\to80$; 8-pixel cells; $P=1$ \\
\method{}, LTX-2.3, T2S & $768\times512\times49$, 24\,fps & Euler, 50 steps, one stage without upsampler & CFG 3, STG 1 at block 28, modality 3, rescale 0.7 (LTX-2.3 preset); benchmark prompt; LTX-2 default negative prompt & bf16; 0 & DA3-Large on the decoded $\widehat L$ at each of the 6 warps $10\to15\to\cdots\to35$; 32-pixel cells; $P=1$ \\
\method{}, LTX-2.3, V2S & $512\times512\times81$, 30\,fps & Euler, 100 steps; inversion of 70 steps, 3 iterations each & None, in inversion and right view; caption of the clip; no negative prompt evaluated & bf16 network, fp32 latent state; 0 & DA3-Large once on the input; warps $30\to40\to\cdots\to80$; 32-pixel cells; $P=1$; left states taken from the inversion \\
\midrule
DissolveStereo$^\dagger$, both backbones, T2S and V2S & As \method{} & Step indices of \cref{tab:supp_ds_port}; V2S inverts all 100 steps & As \method{}; LTX-2.3 evaluates left and right as one batch with per-sample rescaling & Same & Dissolved DepthCrafter (5 steps, dissolve step 30, guidance 1.2, seed 42) on the left video; $d_{\max}$ and depth-to-shift mapping of \method{} \\
\midrule
DissolveStereo, T2S and V2S & $1024\times576\times16$, 8\,fps & DynamiCrafter-1024, DDIM, 50 steps, $\eta=1$ & CFG 7.5, frame-stride input 10; benchmark prompt or caption of the clip; no negative prompt & fp16 autocast; 123 & Conditioned on frame 0, scaled to $1024\times576$ (V2S: after a central 16:9 crop); disparity parameter $k$; dissolved DepthCrafter, dissolve step 30; released query-sharing window $(0, 50)$; warps up to step 34 \\
\midrule
SVG, T2S & $576\times320\times16$, 10\,fps & Zeroscope prior, DDPM, 50 steps; 8 resampling rounds per step above timestep 500, then 2; SVD-XT decoder & CFG 3.5, then 7.5 below timestep 500; benchmark prompt; ``low-quality, blurry, flickering, ghost'' & fp16; 42 & Depth Anything (ViT-L) with RAFT stabilization; 8 cameras from left to right, the last is the right view; maximum baseline $0.72\,k/100$\,m at focal length 800\,px; input: first 16 frames, central $832\times462$ crop \\
SVG, V2S & $512\times512\times16$, 30\,fps & As T2S & As T2S, with the caption of the clip & fp16; 42 & As T2S, with maximum baseline $0.64\,k/100$\,m; input: first 16 frames \\
\midrule
StereoCrafter, T2S & $768\times384\times81$, 16\,fps & DepthCrafter, 8 steps, guidance 1.2, windows of 70 frames with overlap 25; SVD inpainting, 8 steps, guidance 1.01, chunks of 23 frames with overlap 3 & No text input & fp16; 42 & Disparity $(2D-1)\,d$ from DepthCrafter's output $D$, min-max normalized over the clip, with $d=k\%$ of 768\,px; forward splatting at $832\times480$; output is the top-left $768\times384$ crop \\
StereoCrafter, V2S & $512\times512\times81$, 30\,fps & As T2S, except inpainting with 25 steps and guidance 1.5 & No text input & fp16; 42 & As T2S, with $d=k\%$ of 512\,px \\
\midrule
StereoWorld, T2S & $832\times480\times81$, 16\,fps & Wan~2.1 1.3B with stereo LoRA ($\alpha=1$), flow-matching Euler, shift 5, 50 steps & CFG 5; benchmark prompt as caption; Wan~2.1 default negative prompt & bf16; 1 and 7, scores averaged & No disparity parameter; the $d_{\max}$ of \method{} matches its output parallax \\
StereoWorld, V2S & $512\times512\times81$, 30\,fps & As T2S; transformer applied to two overlapping spatial tiles & CFG 5; caption of the clip; as T2S & bf16; 0 & As T2S \\
\bottomrule
\end{tabular}
\end{table*}

\begin{table}[t]
\centering
\footnotesize
\setlength{\tabcolsep}{2pt}
\renewcommand{\arraystretch}{1.05}
\caption{\textbf{DissolveStereo$^\dagger$ sampling steps.} Step 0 is the start of sampling. After the first grow pass, each of the six remaining passes rebuilds the right view at the steps in the third column. The last column gives the seven warp-ladder steps in order. Their repeat counts are 8, 8, 3, 6, 6, 6, and 6.}
\label{tab:supp_ds_port}
\begin{tabular*}{\columnwidth}{@{\extracolsep{\fill}}lcll@{}}
\toprule
Schedule & Steps & Grow steps & Warp-ladder steps \\
\midrule
Released (DDIM) & 50 & 0--5 & 6, 9, 14, 19, 24, 29, 34 \\
Wan~2.1, T2S & 50 & 0, 1, 3, 4, 6, 7 & 9, 13, 20, 26, 31, 35, 38 \\
Wan~2.1, V2S & 100 & 0, 3, 5, 8, 11, 14 & 17, 26, 40, 51, 61, 69, 76 \\
LTX-2.3, T2S & 50 & 0, 3, 6, 9, 12, 15 & 17, 23, 31, 36, 40, 42, 44 \\
LTX-2.3, V2S & 100 & 0, 7, 13, 20, 25, 31 & 36, 48, 64, 74, 81, 86, 90 \\
\bottomrule
\end{tabular*}
\end{table}

\paragraph{Released weights and code.}
{\raggedright\def\UrlBreaks{\do\/\do\-\do\_\do\.}%
\method{} and DissolveStereo$^\dagger$ use \nolinkurl{Wan-AI/Wan2.1-T2V-1.3B-Diffusers}~\cite{wan2025wan} with its default UniPC solver, and \nolinkurl{ltx-2.3-22b-dev} from \nolinkurl{Lightricks/LTX-2.3}~\cite{hacohen2026ltx} with the text encoder \nolinkurl{google/gemma-3-12b-it}. \method{} estimates depth with \nolinkurl{depth-anything/da3-large}~\cite{lin2025depth}. The baselines run their public code with the published weights:
DissolveStereo (commit \texttt{d9f8ad4}) with \nolinkurl{Doubiiu/DynamiCrafter_1024} (DynamiCrafter) and \nolinkurl{tencent/DepthCrafter}~\cite{hu2024-DepthCrafter};
SVG (\texttt{a8ee125}) with \nolinkurl{cerspense/zeroscope_v2_576w}, the decoder of Stable Video Diffusion~\cite{blattmann2023stable}, Depth Anything, and RAFT;
StereoCrafter (\texttt{e307077}) with \nolinkurl{TencentARC/StereoCrafter}, \nolinkurl{tencent/DepthCrafter}, and \nolinkurl{stable-video-diffusion-img2vid-xt-1-1};
StereoWorld (\texttt{2f4e783}) with the LoRA \nolinkurl{KXingLab/stereoworld} on \nolinkurl{Wan-AI/Wan2.1-T2V-1.3B}.\par}

\paragraph{DissolveStereo$^\dagger$.}
We keep the released settings for dissolved DepthCrafter depth, all seven grow passes, the latent bank, the border blend, and the repeat counts in the warp ladder. As in the released method, the views share unmasked attention queries during the grow passes and through the first ladder step. We make the following adjustments for the new backbones and the matched comparison.
\begin{itemize}[leftmargin=*,itemsep=1pt,topsep=2pt]
\item \emph{Step indices.} A DDIM latent with cumulative signal rate $\bar\alpha$ has the signal-to-noise ratio of a flow-matching latent at $t=\sqrt{1-\bar\alpha}/(\sqrt{\bar\alpha}+\sqrt{1-\bar\alpha})$. We map each released step to the backbone step nearest in $t$ (\cref{tab:supp_ds_port}).
\item \emph{Resampling.} Both backbones sample deterministically, so each ladder repeat re-noises the holes to the step's noise level with fresh noise. This replaces the DDIM noise at $\eta=1$.
\item \emph{Disparity.} DissolveStereo$^\dagger$ uses the $d_{\max}$ of \method{} and its depth-to-shift mapping: clip-wide normalization, zero disparity at the farthest surface, and shifts rounded to whole latent cells. The released code truncates the shift instead.
\item \emph{Conditioning.} We supply no first frame. For text-to-stereo, we use our generated left video. For conversion, we invert the input through all 100 steps because the grow passes start at step 0.
\item \emph{LTX-2.3.} We batch the two views together in the transformer and rescale guidance separately for each view.
\end{itemize}
\Cref{sec:supp_flops} details the repeated passes, query sharing, and skipped unused evaluations of this adaptation on Wan~2.1, as well as StereoWorld's tiling.

\subsection{Metrics and Aggregation}
\label{sec:supp_metrics}

We use the two metrics reported by DissolveStereo~\cite{shi2026dissolvestereo}, MEt3R~\cite{asim2025met3r} and CLIP-F, and add iSQoE~\cite{tamir2025makes}. Lower scores are better for iSQoE and MEt3R. Higher scores are better for CLIP-F and the three right-view VBench dimensions, IQ, TF, and AQ~\cite{huang2023vbench}. \Cref{tab:supp_metrics} gives the settings for each metric.

\begin{table*}[t]
\centering
\footnotesize
\setlength{\tabcolsep}{4pt}
\renewcommand{\arraystretch}{1.08}
\caption{\textbf{How we compute each metric.} The Frames column gives the views and frames scored for an output of length $T$. When we sample 16 frames, we space them evenly across the video. Image sizes are width by height. We resize each view frame by frame. We used PyTorch~2.9.1, torchvision~0.24.1, open\_clip~3.3.0, pyiqa~0.1.16, MEt3R~1.0.1, and FeatUp~0.1.2.}
\label{tab:supp_metrics}
\begin{tabular}{@{}l>{\raggedright\arraybackslash}p{0.31\textwidth}l>{\raggedright\arraybackslash}p{0.43\textwidth}@{}}
\toprule
Metric & Model and weights & Frames & Input preprocessing and output \\
\midrule
iSQoE & Released iSQoE checkpoint \texttt{isqoe\_1\_1}; DINOv2 ViT-S/14 with cross-view attention and LoRA & 16, L and R & Bicubic, antialiased resize of each view to $1280\times720$, regardless of aspect ratio; the model crops to a multiple of 14 pixels and applies ImageNet normalization. One score per frame pair. \\
MEt3R & Official implementation; MASt3R ViT-L (\texttt{MASt3R\_ViTLarge\_}\allowbreak\texttt{BaseDecoder\_512\_}\allowbreak\texttt{catmlpdpt\_metric}); DINO ViT-S/16 features upsampled with FeatUp (JBU) & 16, L and R & Bilinear, antialiased resize to $256\times256$, regardless of aspect ratio; values mapped to $[-1,1]$. Point-cloud rendering at $256\times256$, cosine feature distance. One score per frame pair. \\
CLIP-F & OpenAI CLIP ViT-B/32 (open\_clip \texttt{ViT-B-32-quickgelu}, \texttt{openai} weights) & 16, L and R & Bicubic resize of the shorter side to 224, $224\times224$ center crop, CLIP normalization. Cosine similarity of the normalized left and right embeddings. \\
IQ & MUSIQ trained on SPAQ (pyiqa \texttt{musiq-spaq}) & 16, R & If the longer side exceeds 512 pixels, bilinear resize without antialiasing to a longer side of 512 (\eg, $832\times480\to512\times295$); values in $[0,1]$. MUSIQ score divided by 100. \\
TF & None & all $T$, R & Output resolution, 8-bit RGB. $(255-\bar e)/255$, where $\bar e$ is the mean absolute difference between consecutive frames. \\
AQ & LAION aesthetic predictor (linear head \texttt{sa\_0\_4\_vit\_l\_14\_linear}) on OpenAI CLIP ViT-L/14 weights (open\_clip \texttt{ViT-L-14}, \texttt{openai}) & 16, R & Bicubic resize of the shorter side to 224 without antialiasing, $224\times224$ center crop, CLIP normalization; normalized embedding. Predicted score divided by 10. \\
\bottomrule
\end{tabular}
\end{table*}

\paragraph{Evaluators.}
We use one scoring script for all comparisons and ablations. It decodes videos to 8-bit RGB with FFmpeg and runs the evaluators on NVIDIA L4 GPUs. DissolveStereo names a CLIP-score package but gives neither the CLIP model nor the MEt3R settings. This limits direct comparison of absolute CLIP-F and MEt3R scores across the two papers.

For IQ, TF, and AQ, we implement the corresponding VBench dimensions and evaluate each video individually. 

\paragraph{Aggregation.}
For a video with $T>16$ frames, we evaluate 16 evenly spaced frames, using zero-based indices $\operatorname{round}\!\big(i\,(T-1)/15\big)$ for $i=0,\dots,15$. For $T\le16$, we use every frame. We average frame scores within each video, then average the video scores. iSQoE, MEt3R, and CLIP-F compare corresponding left and right frames. IQ and AQ use only the right view.

\paragraph{Output geometry.}
We score each method's own stereo output at the size and length listed in \cref{tab:supp_config}. Each metric applies only the preprocessing in \cref{tab:supp_metrics}. The two views always have matching dimensions and frame counts, so we pair frames by index.

For StereoCrafter text-to-stereo, the left view is the top-left $768\times384$ crop of the Wan~2.1 video used by its inpainting stage. SVG returns the first 16 frames after passing them through its autoencoder. For text-to-stereo it first takes a vertically centered $832\times462$ crop and resizes it to $576\times320$. The original DissolveStereo uses the video that DynamiCrafter animates from the first frame. The other methods preserve the generated Wan~2.1 or LTX-2.3 left view, or the input clip, up to re-encoding. Thus SVG's 16 scored frames cover only the start of the input, while the 16 scored frames of an 81-frame output span the whole clip.

\subsection{Sampling Schedules}
\label{sec:supp_settings}

For text-to-stereo on Wan~2.1, we use 50 UniPC steps and warp at steps $5\to10\to15\to20$. The first step after each warp is first-order. On LTX-2.3, we use a single stage of 50 Euler steps without the upsampler and warp at $10\to15\to\cdots\to35$. For conversion, both backbones use 100 Euler steps and warp at $30\to40\to\cdots\to80$. \Cref{tab:supp_config} gives the guidance settings, and \cref{tab:supp_inversion} gives the inversion settings and warp noise levels. Steps are numbered as in \cref{sec:supp_v2s}. We estimate depth from the decoded $\widehat L$ at each warp in text-to-stereo and once from the input in conversion. All configurations use boundary padding $P=1$.

\subsection{User Study}
\label{sec:supp_user_study}

\paragraph{Comparisons and samples.}
Each of the 40 participants completed 12 text-to-stereo trials followed by 12 conversion trials. In each task, participants compared \method{} with four baselines (DissolveStereo$^\dagger$, SVG, StereoCrafter, and StereoWorld) on three different examples per baseline. We used 12 distinct prompts from the 100-prompt benchmark and 12 distinct clips from the 50-clip Stereo4D set. Both results in each pair used the same left video, either the Wan~2.1 output or the input clip. SVG also passed that view through its autoencoder.

\begin{figure*}[t]
\centering
\begin{minipage}[b]{0.40\textwidth}
\centering
\IfFileExists{figures/assets/user_study/vrbox.jpg}{%
  \includegraphics[height=2.75cm]{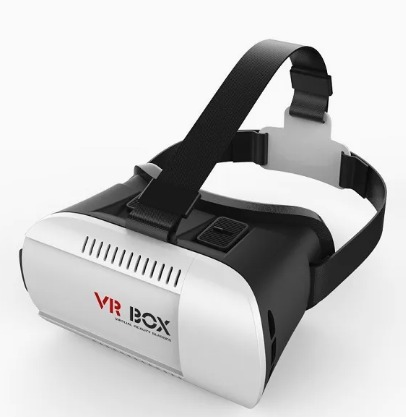}%
}{%
  \fbox{\parbox[c][2.6cm][c]{0.6\linewidth}{\centering\small
    Photo of the VR Box headset\\(to be added)}}%
}\par\smallskip
{\small (a) Headset}\par\medskip
\IfFileExists{figures/assets/user_study/companion_view.jpg}{%
  \includegraphics[width=\linewidth]{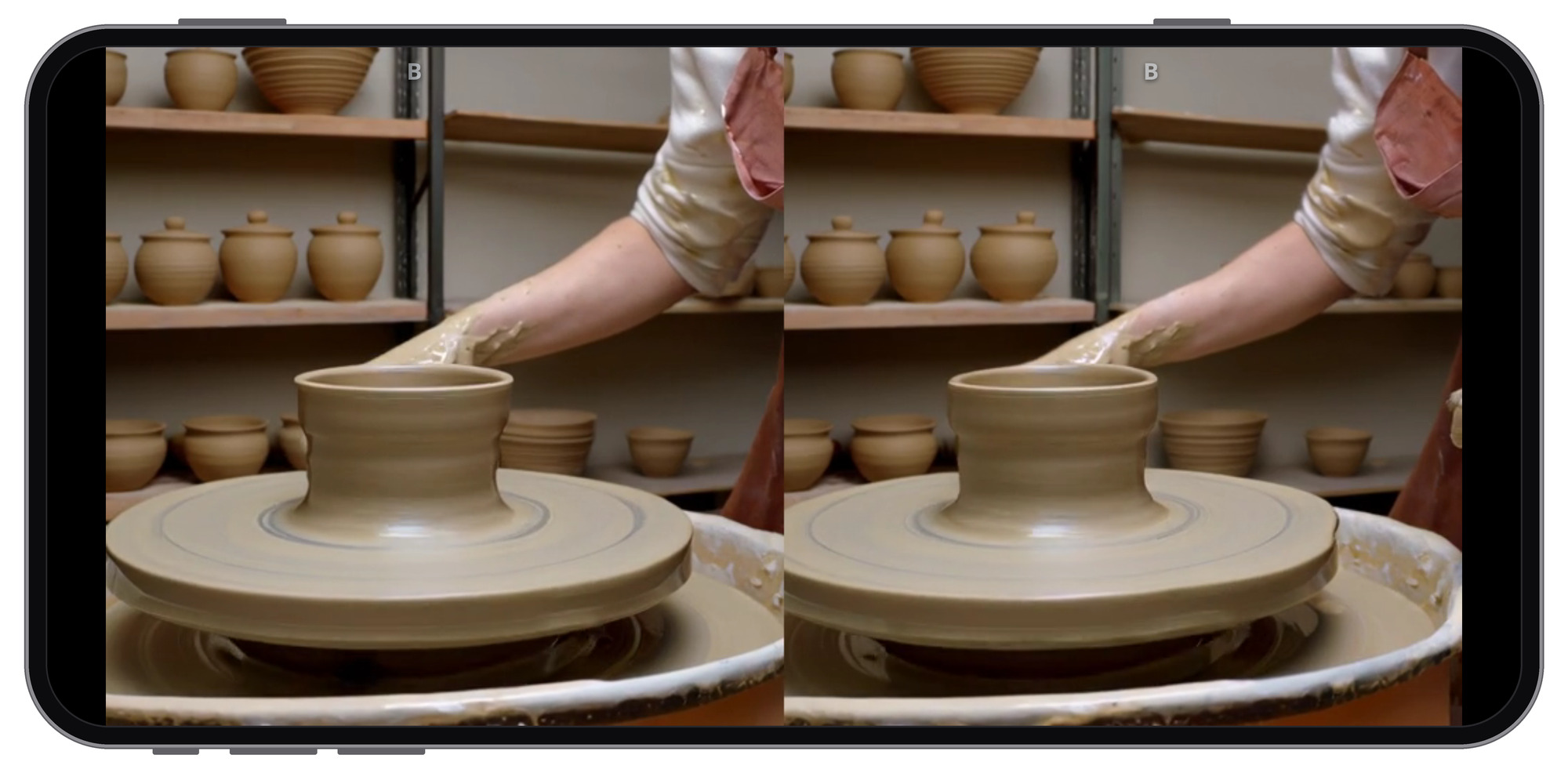}%
}{%
  \fbox{\parbox[c][3.2cm][c]{0.9\linewidth}{\centering\small
    Phone screen in the headset\\(to be added)}}%
}\par\smallskip
{\small (b) Phone screen in the headset}
\end{minipage}\hfill
\begin{minipage}[b]{0.57\textwidth}
\centering
\IfFileExists{figures/assets/user_study/website_trial.jpg}{%
  \includegraphics[width=\linewidth]{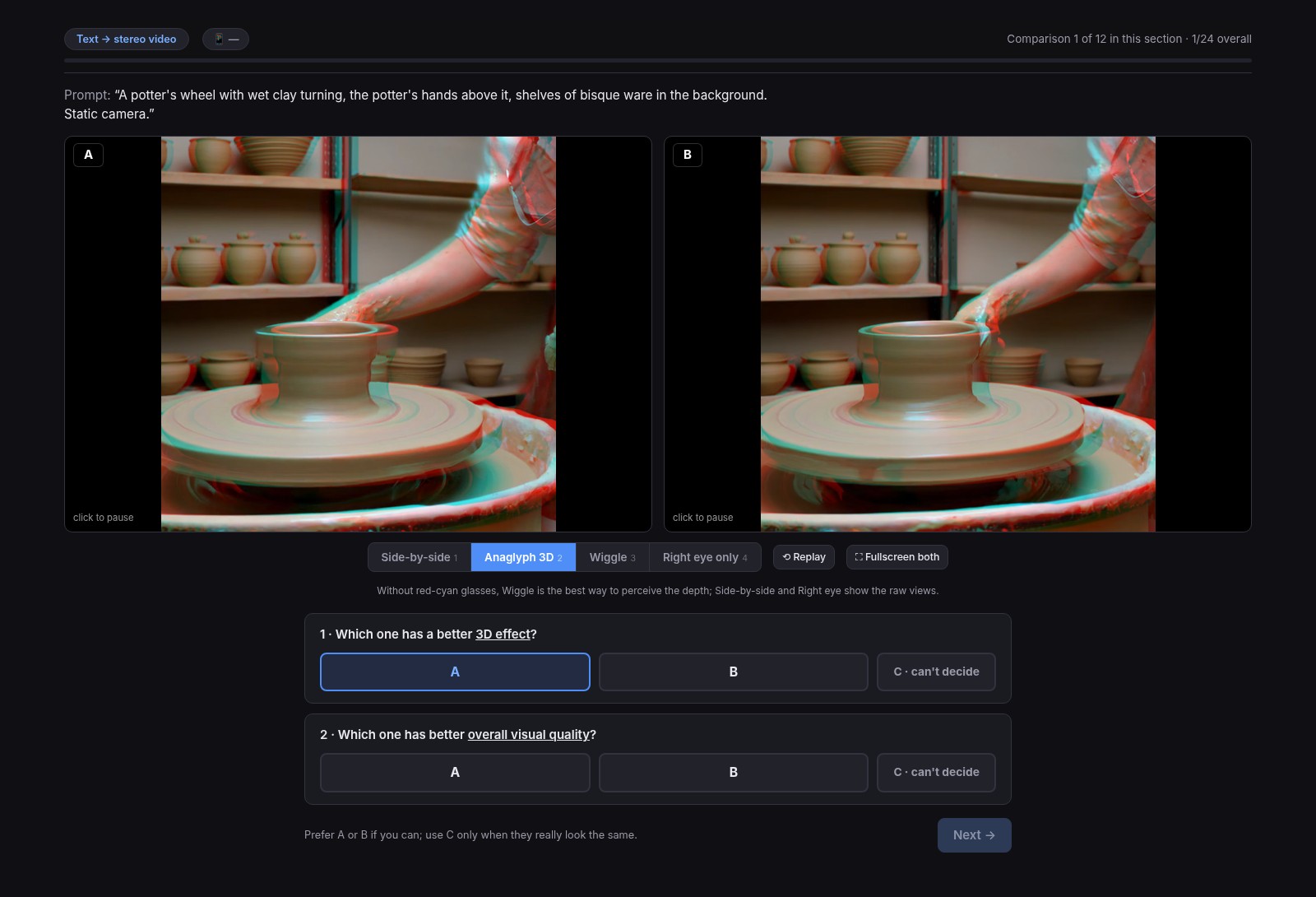}%
}{%
  \fbox{\parbox[c][6.4cm][c]{0.9\linewidth}{\centering\small
    Screenshot of the study page\\(to be added)}}%
}\par\smallskip
{\small (c) Study page on the computer}
\end{minipage}
\caption{\textbf{How participants viewed and rated each pair.} (a) The VR Box headset held an iPhone 16 Pro Max. The phone is removed here. (b) The phone display during the potter's wheel trial, reproduced at screen resolution with an illustrated outline. Each eye sees its own half of the stereo video. The letter above each view identifies the result, here B. (c) The computer page for the same trial shows the prompt, trial progress, and previews of A and B in the default red-cyan mode. Participants judged the videos in the headset and used this page to answer both questions and advance. The page also offered replay, full-screen, and view-mode controls.}
\label{fig:supp_vrbox}
\end{figure*}

\paragraph{Study Pipeline.}
Participants watched the videos on an iPhone 16 Pro Max in a VR Box headset and answered on a computer (\cref{fig:supp_vrbox}). The computer advanced the phone to the next trial. In each trial, both videos looped in sync. Participants could switch between A and B at any time and see the same moment in each video. Only the selected video was visible, and the labels concealed the method names.

\paragraph{Headset.}
The phone displayed the video in landscape on a black background (\cref{fig:supp_vrbox}a,b). Each trial opened on A. Participants switched views with a handheld remote connected to the phone. The companion page mapped Left Arrow and Page Up to A, Right Arrow and Page Down to B, and a screen tap to switching views. A small letter above each eye's view identified the current result. A larger letter flashed after each switch, and the computer page updated to show the same selection.

\paragraph{Study page.}
The computer showed the prompt for a generated video or a one-sentence description for a real clip (\cref{fig:supp_vrbox}c). It also showed both results as red-cyan anaglyphs by default. Because anaglyphs alter colors, we asked participants to judge the videos in the headset. We asked them to choose A or B when they could see a difference and C when the results looked the same. They could revise either answer before pressing Next, which became available once they had answered both questions. They could replay both videos from the start, with the headset returning to A, but could not revisit a previous trial.

\paragraph{Procedure.}
Participants practiced with a real stereo clip from Stereo4D, drawn from outside the 50-clip test set. The headset showed PRACTICE above each view until the participant started the trials from the computer. Between tasks, the computer introduced the next task while the headset displayed a waiting message.

Each trial asked “Which one has a better 3D effect?” and “Which one has better overall visual quality?” The choices were “A”, “B”, and “C $\cdot$ can't decide”. In the first 20 sessions, the median time was 30\,s per trial and 16 minutes per participant for all 24 trials.

\paragraph{Order and sides.}
For each study version, we randomized trial order within each task and assigned each method to A or B once. All participants in that version saw the same assignments. In both versions, \method{} appeared as A in 12 of the 24 trials, including one or two of the three trials for each baseline in each task.

\ifdefined\StereoGraftMainDocument\else\enlargethispage{\baselineskip}\fi

\paragraph{Ethics and consent.}
All participants were volunteers and gave verbal informed consent before the session. Participants could stop at any time. The study recorded no personal or identifying information: each session stored only the A/B answers and the time spent on each trial. We did not seek review by an institutional review board, because the study was a minimal-risk preference test in which participants watched short videos in a consumer VR viewer and chose between two results, with no intervention, deception, or collection of personal data.
\FloatBarrier
\newenvironment{suppinplacetable}[1][]{\par\noindent\begin{minipage}{\textwidth}\captionsetup{type=table}}{\end{minipage}\par}
\twocolumn[{%
\section{Prompt List}
\label{sec:supp_prompts}
\begingroup
\expandafter\let\csname table*\endcsname\suppinplacetable
\expandafter\let\csname endtable*\endcsname\endsuppinplacetable
\begin{table*}[t]
\centering
\footnotesize
\setlength{\tabcolsep}{0pt}
\renewcommand{\arraystretch}{1.18}
\caption{\textbf{Example text-to-stereo prompts.} These 20 prompts come from the set of 100 used in the main paper and in the LTX-2.3 and StereoWorld comparisons (\cref{tab:ltx_dissolve,tab:stereoworld}).}
\label{tab:supp_prompts20}
\begin{tabular}{@{}p{0.485\textwidth}@{\hspace{0.03\textwidth}}p{0.485\textwidth}@{}}
\toprule
\begin{tabular}[t]{@{}>{\raggedleft\arraybackslash}p{1.6em}@{\hspace{0.45em}}>{\raggedright\arraybackslash}p{\dimexpr0.485\textwidth-2.05em\relax}@{}}
1. & A brass diving helmet resting on a workbench in the foreground, coils of rope and a porthole window behind it, dust turning in the light from the window. \\
2. & A market stall of glass jars in the near foreground, the vendor's hands moving among them, a busy street receding behind. \\
3. & A model sailing ship on a table, its rigging sharp in front, a bookshelf wall softly behind it, afternoon light from the side. \\
4. & A blacksmith's anvil in the foreground with sparks falling, the forge glowing in the middle distance, tools hanging on the far wall. \\
5. & A vintage typewriter on a desk, keys catching the light, a lamp and a stack of paper behind, a dim study receding. \\
6. & A potter's wheel with wet clay turning, the potter's hands above it, shelves of bisque ware in the background. \\
7. & A fern uncurling in the near foreground of a rainforest floor, layered trunks behind it, mist between them. \\
8. & A carousel horse standing still in the foreground, painted and chipped, the rest of the ride and a fairground behind it at dusk. \\
9. & A wooden rowboat drawn up on shingle in the foreground, gentle surf behind it, a rocky headland far off. \\
10. & A church organ console in the foreground, pipes rising in the middle distance, a vaulted nave far behind. \\
\end{tabular}
&
\begin{tabular}[t]{@{}>{\raggedleft\arraybackslash}p{1.6em}@{\hspace{0.45em}}>{\raggedright\arraybackslash}p{\dimexpr0.485\textwidth-2.05em\relax}@{}}
11. & A fishmonger's ice table crowded with fish in front, the vendor behind it, a covered market hall receding. \\
12. & A watchmaker's bench with a movement under a loupe, parts trays behind, a shuttered window beyond. \\
13. & A rope bridge's first planks filling the foreground, the span sagging away across a gorge, far cliffs in haze. \\
14. & A beekeeper's smoker resting on a fence rail in front, hives in the middle ground, hills far behind. \\
15. & A hardware store bin of loose nails in front, aisles of shelving receding, a lit doorway at the end. \\
16. & A birdbath with a sparrow bathing in the foreground, a hedge behind it, a house further back. \\
17. & A grand piano's open lid and strings in the foreground, the pianist's hands, a window wall with city beyond. \\
18. & A cathedral gargoyle in the near foreground, the roofline falling away behind it, a city far below in mist. \\
19. & A tide gauge post ringed with weed in front, a jetty running back, moored dinghies at its far end. \\
20. & A florist's buckets of stems crowding the foreground, the shop's interior behind, a wet pavement through the door. \\
\end{tabular} \\
\bottomrule
\end{tabular}
\end{table*}

\endgroup
}]

\end{document}